\pdfoutput=1
\documentclass[10pt,twocolumn,letterpaper]{article}

\usepackage[pagenumbers]{cvpr}

\usepackage{microtype}
\usepackage{multirow}
\usepackage{array}
\usepackage{tikz}
\usepackage{needspace}
\usepackage{placeins}
\usepackage{stfloats}
\definecolor{cvprblue}{rgb}{0.21,0.49,0.74}
\usepackage[pagebackref,breaklinks,colorlinks,allcolors=cvprblue]{hyperref}

\newcommand{\publicationfigurewidth}{139.7mm}

\newcommand{\af}{AtlasField\xspace}
\newcommand{\afvae}{AtlasField-VAE\xspace}

\newcommand{\Figure}[1]{Figure~\ref{fig:#1}}
\newcommand{\Table}[1]{Table~\ref{tab:#1}}
\newcommand{\Eq}[1]{Eq.~\ref{eq:#1}}
\newcommand{\Eqp}[1]{Eq.~(\ref{eq:#1})}
\newcommand{\Sec}[1]{Sec.~\ref{sec:#1}}
\newcommand{\Section}[1]{Section~\ref{sec:#1}}

\newcommand{\real}{\mathbb{R}}

\newcommand{\ba}{\mathbf{a}}
\newcommand{\bn}{\mathbf{n}}
\newcommand{\bq}{\mathbf{q}}
\newcommand{\bx}{\mathbf{x}}
\newcommand{\bz}{\mathbf{z}}

\newcommand{\EvalRankFirst}[1]{\textbf{#1}}
\newcommand{\EvalRankSecond}[1]{\underline{#1}}
\newcommand{\EvalRankLegend}{Best in \textbf{bold}, second best \underline{underlined}}
\newcommand{\EvalOurs}{\textbf{Ours}}

\definecolor{LowRateShade}{HTML}{DCEFE3}
\newcommand{\LowRate}[1]{{\setlength{\fboxsep}{1.2pt}\colorbox{LowRateShade}{#1}}}

\title{AtlasField: Learning Textured 3D Assets as Continuous Atlases}
\author{%
\normalsize Slava Elizarov\textsuperscript{*}\quad Alexey Bokhovkin\quad Konstantinos Tertikas\quad Mehmet Kerim Yucel\\
Canva\\[-0.2em]
{\small\textsuperscript{*}Project lead}\\[0.35em]
{\small\href{https://slava.graphics/atlasfield/}{\nolinkurl{slava.graphics/atlasfield}}}}
\hypersetup{%
  pdftitle={AtlasField: Learning Textured 3D Assets as Continuous Atlases},
  pdfauthor={Slava Elizarov, Alexey Bokhovkin, Konstantinos Tertikas, Mehmet Kerim Yucel}}

\begin{document}
\twocolumn[{%
\renewcommand\twocolumn[1][]{#1}%
\maketitle
\vspace{-2.0em}
\begingroup\centering
\captionsetup{type=figure}
\includegraphics[width=\textwidth]{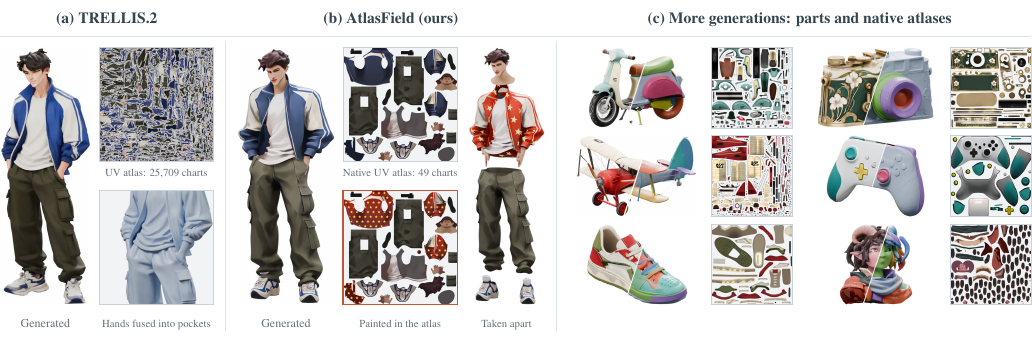}%

\captionof{figure}{\textbf{Same image, same look, different surface.} \af{} generates textured 3D assets with native UV atlases and separable parts. (a)~TRELLIS.2 fuses the hands into the pockets, and its texture atlas breaks into 25{,}709 charts. (b)~From the same input image, \af{} keeps the hands separate and lays out 49 charts that follow the garments. We recolor the jacket and paint stars directly in its atlas, then move its components apart. (c)~More \af{} generations with their native atlases. Each split view shows the texture on the left and the connected components on the right.}
\label{fig:teaser}
\par\endgroup
\vspace{0.5em}
}]

\begin{abstract}
  AI-generated 3D assets look right, but are built poorly for graphics pipelines. Leading generators define geometry in 3D space, where nearby surfaces merge: a jacket fuses to the torso beneath it, a hand to the pocket it rests in. Furthermore, once unwrapped, their UV maps shatter into hundreds of fragments. A surface defined over its UV atlas avoids both: no unwrapping is needed, and points that are neighbors within a chart are neighbors on the surface by construction. Earlier atlas-based generators, however, store this surface as a pixel grid, losing detail. They also reconstruct charts without joining their boundaries. We introduce AtlasField, a representation that combines the best of both worlds: the visual fidelity and continuity of 3D-space generators and the editability of atlas-based ones. AtlasField represents geometry, appearance, and chart support as continuous fields over a UV atlas, with a boundary transition map that joins atlas cuts. Metric-guided meshing converts it into a mesh that keeps the native UVs. Chamfer distance, the standard measure of geometric accuracy, compares only point positions and cannot tell whether surfaces were wrongly joined or split. We therefore propose surface-structure metrics: false-connection and false-disconnection rates, and paired geodesic distortion. In reconstruction experiments, our autoencoder, AtlasField-VAE, joins less than 1\% of point pairs that should stay apart, where 3D-space models join over 80\%, and splits less than 1\% of pairs that should stay joined, where raster-atlas methods split over half. AtlasField-VAE keeps Chamfer distance close to the best 3D-space autoencoders and reconstructs texture most faithfully in our comparison. We also train an AtlasField-based generator that is competitive with leading 3D generators in rendered appearance, and goes from an input image to a textured mesh 1.5--5$\times$ faster than the baselines. Its assets come with native atlases and separable parts, so they can be retextured and taken apart without unwrapping or segmentation.

\end{abstract}

\Needspace{6\baselineskip}
\section{Introduction}
\label{sec:intro}

Recent 3D generators have reached striking visual fidelity~\citep{Xiang2025NativeCompactSLAT,Hunyuan2025Hunyuan3D21,Li2025Step1X3D,Li2025TripoSG}, yet their outputs often need substantial manual rework, limiting their adoption in graphics workflows.\footnote{CGTrader's 2026 market report attributes 17.6\% of uploads but only 1.1\% of marketplace revenue to AI-generated models (June 2025--May 2026).} In an artist-made character, a hand resting in a pocket and a jacket over the body are usually separate surfaces. Generators and their 3D-space autoencoders often fuse them (\Figure{teaser}a, \Figure{qual-vae}), erasing the hidden part of the hand or the body under the jacket. Restoring these surfaces requires rebuilding geometry and connectivity before the asset can be edited or animated.

The fusion starts in the representation. Most recent native 3D generators decode geometry in ambient 3D space, as occupancy, signed distance, or local surface elements stored in voxels~\citep{Li2025TripoSG,Hunyuan2025Hunyuan3D21,Xiang2025Structured3DLatents,Xiang2025NativeCompactSLAT}. Sheets that lie closer together than the representation can resolve merge into one. Unwrapping the result cannot restore a lost surface, and it cuts the rest into hundreds to tens of thousands of small charts~\citep{Srinivasan2024Nuvo,Wang2025PartUV}. Chamfer distance, the standard evaluation metric, detects neither defect: it compares positions, not connectivity or UV layout.

A UV atlas defines surface neighborhoods independently of 3D position. Geometry images store a surface as a raster image over this domain~\citep{Gu2002GeometryImages,Sander2003MultiChartGeometryImages}. Omages, Geometry Image Diffusion, and DiffGI learn to generate them~\citep{Yan2024Object64x64,Elizarov2024GeometryImageDiffusion,Shim2026DiffGI}. These raster-atlas methods fail in two separate ways. The pixel grid loses detail: sharp features alias, and narrow charts may disappear. Generated images also do not carry connectivity between charts. Each chart is reconstructed independently, and connected surfaces stay open along their cuts.

\paragraph{Contributions.}
\begin{itemize}
\item We introduce \textbf{\af}, a surface-first representation of a textured 3D asset: continuous fields of position, color, and chart support over its 2D atlas, equipped with a boundary transition map (\Section{atlasfield}). Connectivity follows the atlas, independently of 3D proximity. Evaluating the fields at any UV coordinate avoids a fixed pixel grid, and the transition map specifies which boundaries to connect.
\item \textbf{\afvae}, an autoencoder that compresses our representation into a compact set of latent vectors and decodes this set into differentiable neural fields that can be queried at any UV coordinate. Their derivatives drive \textbf{metric-guided meshing}, which adapts the triangulation to the curvature of the decoded surface and keeps its native UVs (Sections~\ref{sec:vae} and~\ref{sec:export}).
\item An \textbf{image-conditioned generator} in the \af{} latent space, which produces assets with native atlases and separable parts. It achieves the lowest LPIPS and the highest 3D-shape similarity to the reference assets and runs faster than every baseline (Sections~\ref{sec:generation}, \ref{sec:gen-results}, and~\ref{sec:editing}).
\item \textbf{Surface-structure metrics}: false-connection and false-disconnection rates, and paired geodesic distortion. They expose fusion in 3D-space autoencoders and fragmentation in raster-atlas methods, while \afvae{} does neither, with competitive Chamfer distance (Sections~\ref{sec:metrics} and~\ref{sec:recon-vae}).
\end{itemize}

\section{Related Work}
\label{sec:related}

\paragraph{3D-space generation.}
Implicit representations define a surface by an occupancy or distance field in 3D, from which a mesh is extracted~\citep{Mescheder2019OccupancyNetworks,Park2019DeepSDF,Lorensen1987MarchingCubes}. 3DShape2VecSet encodes such a field as a set of latent vectors~\citep{Zhang2023Shape2VecSet}. Its decoder is a neural field in which each 3D query point cross-attends to the set. Michelangelo, Dora, TripoSG, and Hunyuan3D~2.1 build on this design~\citep{Zhao2023Michelangelo,Chen2025Dora,Li2025TripoSG,Hunyuan2025Hunyuan3D21}. TRELLIS instead uses structured sparse voxel latents~\citep{Xiang2025Structured3DLatents}. TRELLIS.2's O-Voxel supports open surfaces but places one mesh vertex in each active voxel, so sheets passing through the same voxel share that vertex~\citep{Xiang2025NativeCompactSLAT}. To obtain textures, these methods unwrap the extracted mesh and bake appearance onto it~\citep{Xiang2025NativeCompactSLAT,Hunyuan2025Hunyuan3D21,Li2025Step1X3D,Huang2025MVAdapter}. Part-aware generators produce a separate 3D-space shape per part~\citep{Lin2025PartCrafter,Yang2025OmniPart}, but surfaces within a part can merge, and UVs still come from unwrapping. Direct mesh generators emit vertices and faces through specialized tokenizations and produce compact meshes without appearance~\citep{Siddiqui2024MeshGPT,Chen2024MeshAnything}. SATO generates a mesh from a point cloud as triangle strips and segments its faces into UV charts~\citep{Xu2026SATO}. A standard unwrapper then computes the UV coordinates. Our method keeps the latent-set formulation of 3DShape2VecSet but decodes it over a 2D atlas, generating geometry and texture on native UVs from an image.

\begin{figure*}[t]
\centering
\includegraphics[width=\publicationfigurewidth]{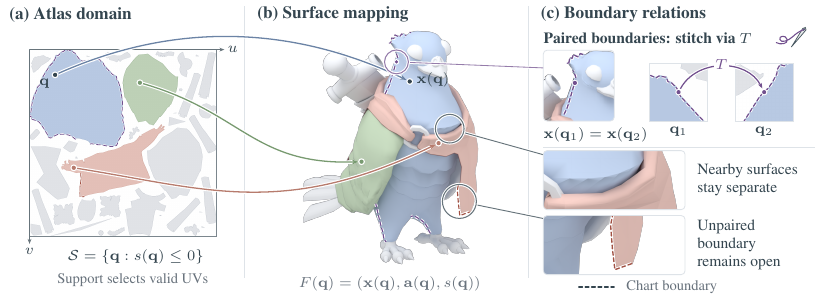}
\caption{\textbf{A 3D surface represented over its 2D atlas.} (a--c)~Matching colors show the body, wing, and cloak in UV and 3D. The boundary transition map $T$ pairs points along atlas cuts, and unpaired boundaries stay open.}
\label{fig:representation-concept}
\end{figure*}

\paragraph{Geometry images and atlas-based generation.}
Geometry images~\citep{Gu2002GeometryImages,Sander2003MultiChartGeometryImages} store a surface as a regular 2D grid of 3D positions. AtlasNet~\citep{Groueix2018AtlasNet} and Neural Geometry Fields~\citep{Sivaram2024NeuralGeometryFields} use continuous maps from 2D patches, without a packed, textured atlas. Omages generates $64\times64$ geometry and material images~\citep{Yan2024Object64x64}, Geometry Image Diffusion couples geometry and albedo diffusion over UV atlases~\citep{Elizarov2024GeometryImageDiffusion}, and DiffGI decodes geometry images with a UV distance field that refines chart boundaries to subpixel precision~\citep{Shim2026DiffGI}. All three sample positions from a fixed raster. Our decoder evaluates a continuous surface map at any UV coordinate, together with its derivatives. This opens the classical metric-guided route for parametric surfaces~\citep{Borouchaki2000ParametricMeshing,Dapogny2014MMG} to a learned model.

\paragraph{Assembling charts.}
Multi-chart geometry images connect chart boundaries using the reference surface~\citep{Sander2003MultiChartGeometryImages}, and classical zippering~\citep{Turk1994ZipperedMeshes} and gap filling~\citep{Barequet1995FillingGaps} join mesh pieces. For surfaces reconstructed as several learned parametric patches, \citet{Deng2020BetterPatchStitching} add losses that keep the patches consistent with each other, which reduces the holes between them, while NeuPPS guarantees positional continuity through a shared feature complex built from a supplied patch layout~\citep{Yang2026NeuPPS}. GarmageNet distinguishes open boundaries from sewing boundaries and predicts point-to-point garment stitches~\citep{Liu2025GarmageNet}. We likewise learn boundary correspondence, but predict partner UV coordinates with a neural field in a packed atlas whose support, geometry, and appearance are decoded together.

\paragraph{Evaluating surface structure.}
Chamfer distance, F-score, and normal consistency are the standard metrics for evaluating 3D shape autoencoders~\citep{Zhang2023Shape2VecSet,Chen2025Dora,Xiang2025NativeCompactSLAT}. Geodesic distances capture intrinsic geometry and are widely used in shape comparison~\citep{Elad2003BendingInvariant,Bronstein2006IsometryInvariant}. Log-ratio distortion compares the lengths of corresponding surface paths~\citep{Rodola2012GameTheoretic}. We combine this idea with correspondence-based false-connection and false-disconnection rates, the class-normalized merge and split errors of pair counting~\citep{Rand1971Objective}, to measure changes in both connectivity and intrinsic distances.

\Needspace{8\baselineskip}
\section{Method}
\label{sec:method}

We first define the representation (\Section{atlasfield}), then introduce our autoencoder, \afvae{} (\Section{vae}), and show how a decoded \af{} becomes a mesh (\Section{export}). \Section{generation} describes our image-conditioned generator, and \Section{metrics} our surface-structure metrics.

\subsection{AtlasField}
\label{sec:atlasfield}

\paragraph{Definition.}
An \af is a pair $\mathcal A=(F,T)$ over the atlas domain $\Omega=[0,1]^2$. The first element, $F$, defines geometry, appearance, and chart support as continuous fields,
\begin{equation}
F(\bq)=\big(\bx(\bq),\ba(\bq),s(\bq)\big),\qquad \bq=(u,v)\in\Omega
\label{eq:field}
\end{equation}
where $\bx:\Omega\to\real^3$ maps UV coordinates to surface positions, $\ba:\Omega\to[0,1]^4$ gives RGB albedo with opacity, and $s:\Omega\to\real$ is a truncated signed distance function to the chart boundaries in UV. Chart support is $\mathcal S=\{\bq:s(\bq)\le0\}$, and its connected components are the charts. The second element is a \emph{boundary transition map}
\begin{equation}
T:\partial\mathcal S\to\partial\mathcal S\cup\{\varnothing\}
\label{eq:transition}
\end{equation}
which pairs boundary points along atlas cuts that represent the same surface point, $\bx(T(\bq))=\bx(\bq)$ whenever $T(\bq)\neq\varnothing$, and sends points on open boundaries to $\varnothing$. Charts define surface neighborhoods and $T$ joins them across cuts (\Figure{representation-concept}). Only queries in $\mathcal S$ contribute to the surface.

\paragraph{Properties.}
The field gives a 3D position and appearance at every supported UV coordinate, so generated assets need neither volumetric surface extraction nor UV unwrapping. Geometry and texture can be sampled at independent densities, and denser queries refine the discretization of the same field rather than requiring a new decoded raster. Local surface geometry also comes from the field itself, not from a mesh. With $J_\bx=[\partial_u\bx,\ \partial_v\bx]$,
\begin{equation}
\bn=\frac{\partial_v\bx\times\partial_u\bx}{\|\partial_v\bx\times\partial_u\bx\|},\qquad
G=J_\bx^\top J_\bx
\label{eq:diffgeo}
\end{equation}
give the unit normal $\bn$ and the first fundamental form $G$, which turns a UV step $\mathbf e$ into its squared surface length $\mathbf e^\top G\,\mathbf e=\|J_\bx\mathbf e\|^2$. The tangents $\partial_u\bx,\partial_v\bx$ and the normal supervise the VAE (\Section{vae}), and $G$ drives meshing (\Section{export}).

\subsection{Learning AtlasFields}
\label{sec:vae}

\afvae{} encodes a textured mesh and its atlas into a set of latent vectors $Z=\{\bz_i\}_{i=1}^{N}$, $\bz_i\in\real^d$. A shared neural decoder, conditioned on $Z$, evaluates the fields of \Eq{field}.

\paragraph{Decoder.}
The decoder splits into a \emph{refiner} $R$ and a \emph{field decoder} $D$:
\begin{equation}
F(\bq;Z)=D\big(\bq;\,R(Z)\big)
\label{eq:decoder}
\end{equation}
Self-attention first refines the latent set into $\tilde Z=R(Z)$. The field decoder embeds a UV query with Fourier features~\citep{Tancik2020FourierFeatures}, cross-attends to $\tilde Z$, and predicts $\bx$, $\ba$, and $s$ with separate SIREN heads~\citep{Sitzmann2020SIREN}. Two \emph{boundary heads} predict the partner UV coordinate $\widehat T(\bq)$ across the cut and whether the queried boundary is open. $\tilde Z$ is computed once per asset, so each query costs only a cross-attention block and the output heads.

\begin{figure}[t]
  \centering
  \includegraphics[width=\linewidth]{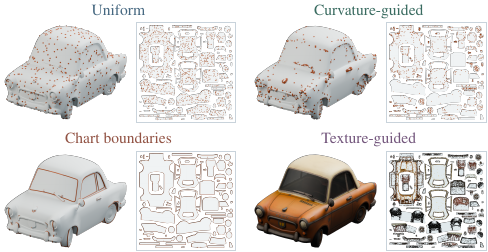}
  \caption{\textbf{Encoder inputs.} Four sets of surface samples, each shown on the surface and in the atlas: uniform samples, and samples guided by curvature, chart boundaries, and texture.}
  \label{fig:vae-overview}
\end{figure}

\begin{figure}[t]
  \centering
  \includegraphics[width=0.88\linewidth]{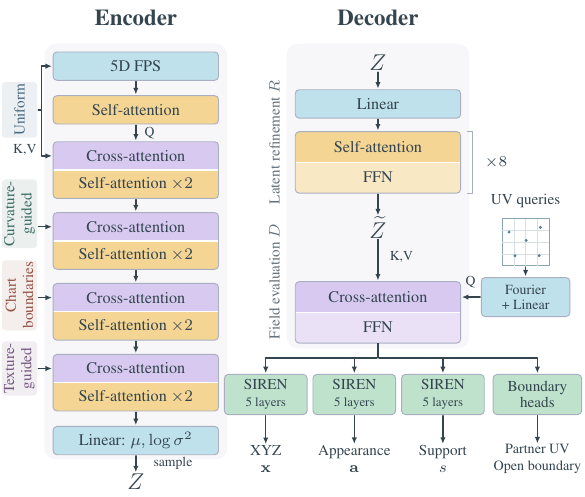}
  \caption{\textbf{\afvae{} architecture.} The encoder aggregates four input sets into latent vectors. The decoder refines them ($R$) once per asset and evaluates fields at UV queries ($D$).}
  \label{fig:architecture}
\end{figure}

\paragraph{Encoder.}
Our encoder follows 3DShape2VecSet and Perceiver IO~\citep{Zhang2023Shape2VecSet,Jaegle2021PerceiverIO}. Each input sample pairs UV and XYZ coordinates with surface attributes. Uniform samples cover the surface broadly but miss sharp features, narrow charts, and texture detail. Following Dora's targeted sampling~\citep{Chen2025Dora}, we therefore add \emph{curvature-guided}, \emph{chart-boundary}, and \emph{texture-guided} input sets (\Figure{vae-overview}). We select $N$ anchors from the uniform samples by farthest point sampling~\citep{Qi2017PointNetPP} in weighted, normalized $(u,v,x,y,z)$ coordinates. Their embeddings initialize latent queries, which gather the four input sets through successive cross-attention stages interleaved with self-attention (\Figure{architecture}). The encoder predicts a Gaussian posterior over $Z$, regularized by a KL term~\citep{Kingma2013VAE}.

\paragraph{Training objective.}
We supervise the VAE at UV queries from the four input sets and from points outside chart support:
\begin{equation}
\mathcal L=\mathcal L_{\rm field}+\mathcal L_{\rm diff}+\mathcal L_{\rm bnd}+\lambda_{\rm KL}\mathcal L_{\rm KL}
\label{eq:objective}
\end{equation}
$\mathcal L_{\rm field}$ applies $L_1$ supervision to position, appearance, and support. Position alone can place a surface near its target while rounding a crease, so \emph{differential supervision}, $\mathcal L_{\rm diff}$, also supervises $\partial_u\bx$, $\partial_v\bx$, and the normal $\bn$ of \Eq{diffgeo}, computed by automatic differentiation. $\mathcal L_{\rm bnd}$ penalizes position disagreement across paired cuts with $L_1$, and supervises partner UVs with smooth $L_1$ and open-boundary labels with binary cross-entropy.

\Needspace{3\baselineskip}
\subsection{From atlas to mesh}
\label{sec:export}
\begin{figure*}[t]
\centering
\includegraphics[width=\textwidth]{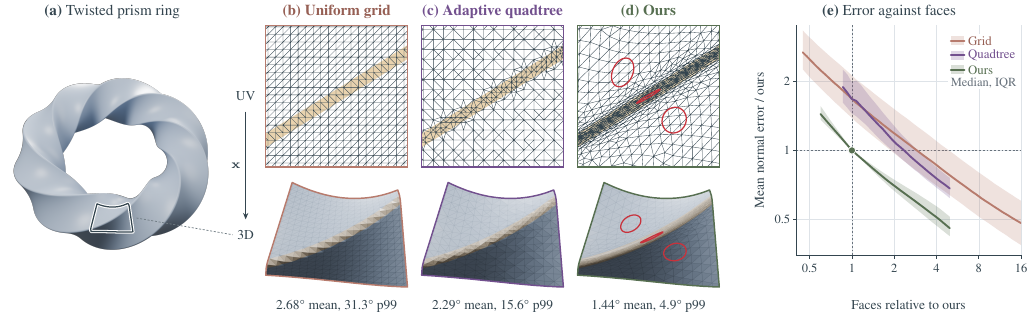}
\caption{\textbf{Metric-guided meshing.} Our metric $M$ concentrates triangles where the surface bends and stretches them along creases. At equal face count, it gives lower normal error than a uniform grid or an adaptive quadtree, which cut the crease (beige) into a staircase. (a)~The surface we triangulate, with one UV window outlined. (b--d)~That window meshed by each method, in UV (top) and lifted to the surface by $\bx$ (bottom). Red ellipses in (d) are unit ellipses of $M$, roughly round on the sides and long and thin along the crease. Labels give the normal error. (e)~The same holds on Sketchfab test assets: error against face count, both relative to our default mesh (dot).}
\label{fig:metric-meshing}
\end{figure*}

A mesh must connect charts across cuts without cracks, and its triangulation should adapt to the surface: dense where it bends, sparse where it is flat, and aligned with creases. Geometry images triangulate an even pixel grid~\citep{Gu2002GeometryImages}, which spends as many faces on flat regions as on creases (\Figure{metric-meshing}b). Since an \af{} is defined over a 2D domain, we triangulate each chart in UV and lift the vertices with $\bx$, as in parametric surface meshing~\citep{Borouchaki2000ParametricMeshing}.

\paragraph{Connecting charts.}
We trace chart boundaries as the zero contours of $s$ with marching squares, simplify them~\citep{Ramer1972PolygonalApproximation,Douglas1973LineSimplification}, and pair each boundary point $\bq$ with its mutual nearest counterpart in 3D, searching first on the chart that contains its predicted partner $\widehat T(\bq)$. Matches predicted open over most of their length are dropped. We then place matching vertices on both sides of each paired cut, keep them fixed while the chart interiors are meshed, and stitch the seams.

\paragraph{Metric-guided meshing.}
Following \citet{Borouchaki2000ParametricMeshing}, we keep the simple goal of a uniform triangulation in which every edge is about one unit long, and change how length is measured in UV. We introduce a Riemannian metric $M$, a $2\times2$ matrix at each UV point that gives a short UV edge $\mathbf e$ the length $\sqrt{\mathbf e^\top M\mathbf e}$, and choose it to achieve desirable triangulation properties:
\begin{equation}
\mathbf e^\top M\,\mathbf e=
\underbrace{\frac{\|J_\bn\mathbf e\|^2}{\theta^2}}_{\text{normal turn}}
+\underbrace{\frac{1}{8\varepsilon}\sum_{k=1}^{3}\mathbf e^\top\lvert H_{x_k}\rvert\,\mathbf e}_{\text{midpoint gap}}
+\underbrace{\frac{\mathbf e^\top G\,\mathbf e}{h_{\max}^2}}_{\text{surface length}}.
\label{eq:meshing-metric}
\end{equation}
The first term grows with how much the normal turns along the edge, the second with how far the straight edge's midpoint strays from the field, and the third with the edge's length on the surface. Each is scaled to reach one at its tolerance, $\theta$, $\varepsilon$, or $h_{\max}$. Here $J_\bn$ is the Jacobian of the normal, $H_{x_k}$ is the Hessian of coordinate $x_k$ and $\lvert H_{x_k}\rvert$ takes the absolute values of its eigenvalues~\citep{Frey2005AnisotropicAdaptation}, and $G$ is the first fundamental form of \Eq{diffgeo}. Edges thus come out short where the surface bends and long where it is flat, and at a crease they are long along it and short across it (\Figure{metric-meshing}d). Starting from a constrained Delaunay triangulation~\citep{CDTContributors2026}, MMG2D~\citep{Dapogny2014MMG,MmgTools2026} adapts the chart interiors toward unit edge length under $M$. Finally, we texture the mesh by sampling $\ba$.

\subsection{Image-conditioned generation}
\label{sec:generation}

We train an image-conditioned flow model~\citep{Lipman2023FlowMatching,Liu2023RectifiedFlow} over the latent set: a multimodal diffusion transformer~\citep{Esser2024SD3} conditioned on frozen DINOv3 features of the input image~\citep{Simeoni2025DINOv3}. The field decoder is invariant to the order of the latent vectors, yet generators trained on unordered latents produced inconsistent atlas layouts (\Section{ablations}). We therefore sort the latent vectors by the Hilbert indices of their encoder UV anchors and apply rotary positional encoding (RoPE) to sequence rank~\citep{hilbert1935stetige,Wu2024PointTransformerV3,Su2024RoFormer}. This exposes an atlas-based order without tying sequence positions to fixed UV locations or semantic parts. At inference, the transformer generates the sequence from noise with classifier-free guidance~\citep{Ho2022CFG}, without encoder anchors or a reference atlas, and the frozen decoder and mesher turn it into a textured asset.

\subsection{Surface-structure metrics}
\label{sec:metrics}
Chamfer distance and other standard evaluation metrics compare extrinsic geometry, where points lie in 3D, not how they connect along the surface. We therefore propose surface-structure metrics to complement them: a false-connection rate (FC), a false-disconnection rate (FD), and paired geodesic distortion (PGD). All three compare a reconstruction with its reference through surface correspondences.

We sample points on the reference surface and map each to the reconstruction, keeping only unambiguous matches. Two points are connected when a path of mesh edges joins them. For pairs of matched points, let $C^{\mathrm{ref}}_{ij}$ and $C^{\mathrm{rec}}_{ij}$ indicate whether points $i$ and $j$ are connected on the reference and on the reconstruction. The \emph{false-connection} rate $\mathrm{FC}=\Pr(C^{\mathrm{rec}}_{ij}{=}1\mid C^{\mathrm{ref}}_{ij}{=}0)$ and the \emph{false-disconnection} rate $\mathrm{FD}=\Pr(C^{\mathrm{rec}}_{ij}{=}0\mid C^{\mathrm{ref}}_{ij}{=}1)$ are the merge and split terms of the pair-counting Rand error~\citep{Rand1971Objective}, each normalized by its reference class and applied to surface points. A pair that stays connected can still gain a shortcut or a detour. To capture these, \emph{paired geodesic distortion} averages, over the pairs $\mathcal C$ connected on both surfaces, the absolute log ratio of corresponding geodesic distances~\citep{Rodola2012GameTheoretic}:
\begin{equation}
\mathrm{PGD}=\frac{1}{|\mathcal C|}\sum_{(i,j)\in\mathcal C}\left|\log\frac{d^{\mathrm{rec}}_{ij}+\delta}{d^{\mathrm{ref}}_{ij}+\delta}\right|
\label{eq:paired-geodesic-distortion}
\end{equation}
where $d^{\mathrm{ref}}_{ij}$ and $d^{\mathrm{rec}}_{ij}$ are heat-method distances~\citep{Crane2017HeatMethod} normalized by the reference bounding-box diagonal, and $\delta$ stabilizes near-zero distances. Together, FC, FD, and PGD separate fusion, fragmentation, and distorted paths.
\begin{table*}[t]
\centering
\caption{\textbf{Reconstruction, surface structure, and appearance.} CD and PGD are multiplied by $10^3$. NC: normal consistency. Cov.: correspondence coverage. FC/FD: false-connection/disconnection rates, \colorbox{LowRateShade}{shaded} below 1\%. Cov., FC, and FD are percentages. Appearance: LPIPS~\citep{Zhang2018LPIPS} of unlit base-color and shaded renders on Sketchfab. ---: geometry-only method. Tri.: mean triangle count. \EvalRankLegend.}
\label{tab:reconstruction-summary}
{\small\setlength{\tabcolsep}{1.5pt}\renewcommand{\arraystretch}{1.06}
\begin{tabular*}{\textwidth}{@{\extracolsep{\fill}}c@{\hspace{4pt}}lrrr@{\hspace{5pt}}rrr@{\hspace{5pt}}rr@{\hspace{5pt}}r@{\hspace{8pt}}rrr@{\hspace{5pt}}rrr@{\hspace{5pt}}r@{}}
\toprule
& & \multicolumn{9}{c}{Sketchfab} & \multicolumn{7}{c}{Toys4K} \\
\cmidrule(lr){3-11}\cmidrule(l){12-18}
& & \multicolumn{3}{c}{Reconstruction} & \multicolumn{3}{c}{Surface structure} & \multicolumn{2}{c}{Appearance} &  & \multicolumn{3}{c}{Reconstruction} & \multicolumn{3}{c}{Surface structure} &  \\
\cmidrule[0.4pt](lr){3-5}\cmidrule[0.4pt](lr){6-8}\cmidrule[0.4pt](lr){9-10}\cmidrule[0.4pt](lr){12-14}\cmidrule[0.4pt](lr){15-17}
 & Method & CD$\downarrow$ & NC$\uparrow$ & Cov.$\uparrow$ & FC$\downarrow$ & FD$\downarrow$ & PGD$\downarrow$ & \shortstack{Base\\color$\downarrow$} & Shaded$\downarrow$ & Tri. & CD$\downarrow$ & NC$\uparrow$ & Cov.$\uparrow$ & FC$\downarrow$ & FD$\downarrow$ & PGD$\downarrow$ & Tri. \\
\midrule
\multirow{4}{*}{\rotatebox{90}{\scriptsize 3D space}} & TRELLIS.2 & \EvalRankFirst{0.63} & \EvalRankFirst{0.990} & \EvalRankFirst{95.5} & 90.71 & \LowRate{\EvalRankFirst{0.00}} & \EvalRankSecond{34.1} & 0.223 & \EvalRankSecond{0.250} & 4.9M & \EvalRankFirst{0.65} & \EvalRankFirst{0.994} & \EvalRankFirst{97.7} & 91.73 & \LowRate{\EvalRankFirst{0.00}} & \EvalRankSecond{26.1} & 5.2M \\
 & Hunyuan3D 2.1 & 20.00 & 0.897 & 72.8 & 83.04 & 3.63 & 55.4 & --- & --- & 1.6M & 12.68 & 0.932 & 81.0 & 86.89 & 1.28 & 35.6 & 1.8M \\
 & Dora-VAE v1.1 & 9.43 & 0.942 & 84.8 & 99.61 & \LowRate{\EvalRankSecond{0.21}} & 68.8 & --- & --- & 4.3M & 4.41 & 0.963 & 91.9 & 99.71 & \LowRate{\EvalRankSecond{0.10}} & 44.3 & 4.5M \\
 & SparseFlex & \EvalRankSecond{0.74} & \EvalRankSecond{0.986} & \EvalRankSecond{93.9} & 87.60 & \LowRate{0.68} & 37.5 & --- & --- & 4.9M & \EvalRankSecond{0.70} & \EvalRankSecond{0.991} & \EvalRankSecond{96.8} & 89.59 & \LowRate{0.37} & 28.2 & 5.2M \\
\midrule
\multirow{3}{*}{\rotatebox{90}{\scriptsize Atlas}} & GIMDiffusion & 2.26 & 0.941 & 84.4 & \LowRate{\EvalRankSecond{0.40}} & 58.59 & 72.3 & \EvalRankSecond{0.190} & 0.304 & 641K & 2.31 & 0.951 & 89.4 & \LowRate{\EvalRankFirst{0.52}} & 65.42 & 57.3 & 633K \\
 & Omages & 16.05 & 0.894 & 82.8 & \LowRate{0.50} & 55.47 & 75.6 & 0.331 & 0.358 & 2.7K & 6.16 & 0.922 & 84.9 & 1.18 & 59.45 & 66.6 & 2.8K \\
 & \EvalOurs & 0.83 & 0.985 & 93.6 & \LowRate{\EvalRankFirst{0.31}} & \LowRate{0.50} & \EvalRankFirst{11.6} & \EvalRankFirst{0.126} & \EvalRankFirst{0.222} & 145K & 0.82 & 0.989 & 96.5 & \LowRate{\EvalRankSecond{0.76}} & \LowRate{0.80} & \EvalRankFirst{9.0} & 120K \\
\bottomrule
\end{tabular*}\par}
\end{table*}

\begin{figure*}[t]
\makebox[\textwidth][c]{%
\includegraphics[width=133.7mm]{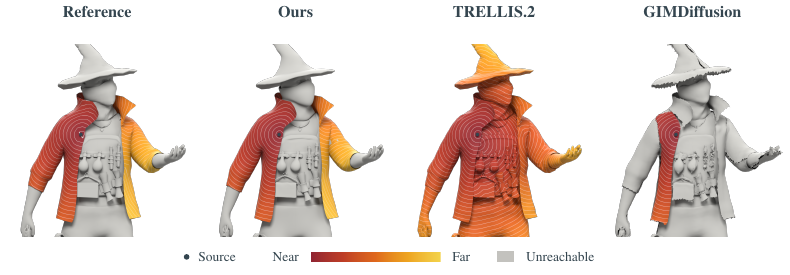}%
\hspace{1.2mm}{\color{black!15}\rule[1mm]{0.3pt}{43mm}}\hspace{1.4mm}%
\includegraphics[width=38mm]{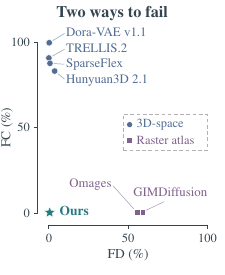}}
\caption{\textbf{Geodesics expose fused and split surfaces.} Left: geodesic distance from the marked point on the jacket. Gray is unreachable. From the jacket, TRELLIS.2 reaches the whole character, GIMDiffusion leaves most of the jacket unreachable, and \afvae{} matches the reference. Right: share of separate pairs wrongly joined (FC) against share of connected pairs wrongly split (FD) on Sketchfab (\Table{reconstruction-summary}). Lower is better on both axes, and TRELLIS.2 is plotted at its FD bound, $<0.001$\%.}
\label{fig:qual-vae}
\end{figure*}

\Needspace{6\baselineskip}
\section{Experiments}
\label{sec:experiments}

\paragraph{Data.}
We train on 143,287 TexVerse assets~\citep{Zhang2025TexVerse} and 7,977 BEDLAM characters~\citep{Black2023BEDLAM}, and condition the generator on renders of them. As in Geometry Image Diffusion (GIMDiffusion)~\citep{Elizarov2024GeometryImageDiffusion}, preprocessing keeps artist-authored charts, repairs small regions with invalid UVs, and repacks all charts into one atlas, each scaled in proportion to its surface area. We test on about 2,300 recent Sketchfab assets that we collected and held out from training (\emph{Sketchfab}), and on Toys4K~\citep{Stojanov2021Toys4K}. For generation, we condition on renders of the Sketchfab assets and on 128 diverse images we generated with GPT-Image~2, which have no reference asset (\emph{Synthetic images}).

\paragraph{Implementation.}
\afvae{} has 190.9M parameters and $N=4096$ latent vectors of dimension $d=64$. The generator conditions on $512\times512$ images through a frozen DINOv3 ViT-L/16 and samples with a 99-step Heun solver at guidance scale 8.5. Architectures, losses, export settings, and training details are in the supplementary material (\Sec{s-ref}).

\paragraph{Baselines.}
Reconstruction baselines are 3D-space autoencoders (TRELLIS.2, Hunyuan3D~2.1, Dora-VAE, and SparseFlex~\citep{He2025SparseFlex}) and raster-atlas methods (GIMDiffusion and Omages). Image-to-3D baselines are TRELLIS.2, Hunyuan3D~2.1, Step1X-3D, TripoSG with MV-Adapter texturing, and Pixal3D~\citep{Li2025Step1X3D,Li2025TripoSG,Huang2025MVAdapter,Li2026Pixal3D}.

\Needspace{6\baselineskip}
\subsection{Reconstruction}
\label{sec:recon-vae}

\paragraph{Reconstruction fidelity.}
\afvae{} reaches competitive Chamfer distance, measured on a million surface samples. Only TRELLIS.2 and SparseFlex reach lower, with more than 30 times our triangle count, and neither keeps a UV atlas (\Table{reconstruction-summary}). \afvae{} also reconstructs texture most faithfully in our comparison, with the lowest base-color and shaded LPIPS.

\paragraph{Neither fused nor split.}
\afvae{} is the only evaluated method that keeps both error rates (FC and FD) below 1\% on both test sets, and its paired geodesic distortion is about a third of the best baseline's. The baselines fail in opposite ways. Every 3D-space autoencoder, including TRELLIS.2 with the best Chamfer distance, joins over 80\% of the pairs that the reference keeps apart: the geometry lies in the right place, but separate surfaces have become one (\Figure{qual-vae}). The raster-atlas methods keep surfaces apart but split over half of the connected pairs. The atlas prevents fusion, and joining its charts prevents splitting: the raster-atlas rows have the first without the second, and ours have both.

\subsection{Image-conditioned generation}
\label{sec:gen-results}
\begin{table*}[p]
\centering
\caption{\textbf{Image-conditioned generation.} Render scores~\citep{Zhang2018LPIPS,Heusel2017FID,Binkowski2018KID} and 3D similarity~\citep{Zhou2024Uni3D,Xue2024ULIP2} use Sketchfab references. Atlas statistics compare our native UV maps with xatlas exports of baseline meshes. Parameter counts include generators and decoders, excluding frozen image encoders. Time reports median runtime from input image to textured mesh on an H200 GPU. KID is multiplied by $10^3$. Eff.: effective chart count. Tiny: surface area (\%) in charts smaller than 0.1\% of total surface area. Conf.: conformal distortion. \EvalRankLegend.}
\label{tab:generation-summary}
{\small\setlength{\tabcolsep}{1.8pt}\renewcommand{\arraystretch}{1.08}
\begin{tabular*}{\linewidth}{@{\extracolsep{\fill}}l*{12}{c}@{}}
\toprule
 & \multicolumn{4}{c}{Rendered appearance} & \multicolumn{2}{c}{3D similarity} & \multicolumn{4}{c}{UV atlas statistics} & \multicolumn{2}{c}{Efficiency} \\
\cmidrule(lr){2-5}\cmidrule(lr){6-7}\cmidrule(lr){8-11}\cmidrule(lr){12-13}
Method & LPIPS$\downarrow$ & DINOv3$\uparrow$ & FID$\downarrow$ & KID$\downarrow$ & Uni3D$\uparrow$ & ULIP-2$\uparrow$ & Charts & \shortstack{Eff.\\charts} & \shortstack{Tiny\\(\%)} & \shortstack{Conf.\\dist.} & \shortstack{Params$\downarrow$\\(B)} & \shortstack{Time$\downarrow$\\(s)} \\
\midrule
TRELLIS.2 & 0.443 & 0.755 & \textbf{4.67} & \textbf{1.09} & \underline{0.826} & 0.834 & 24,834 & 334.0 & 19.64 & 1.07 & 6.19 & \phantom{0}69.9 \\
Hunyuan3D 2.1 & 0.471 & 0.720 & \underline{5.05} & \underline{1.35} & 0.825 & \underline{0.843} & \phantom{00,}563 & \phantom{0}40.5 & \phantom{0}4.37 & 1.03 & 5.31 & \phantom{0}\underline{33.0} \\
Step1X-3D & 0.489 & 0.713 & 7.56 & 2.63 & 0.779 & 0.807 & \phantom{00,}591 & \phantom{0}33.9 & \phantom{0}4.29 & 1.03 & \underline{4.99} & 109.7 \\
TripoSG + MV-Adapter & 0.475 & 0.701 & 7.28 & 2.72 & 0.787 & 0.820 & \phantom{00,}489 & \phantom{0}40.9 & \phantom{0}3.38 & 1.02 & 5.21 & \phantom{0}92.5 \\
Pixal3D & \underline{0.437} & \textbf{0.795} & 6.69 & 2.47 & 0.794 & 0.807 & 35,900 & 585.0 & 25.80 & 1.08 & 6.52 & \phantom{0}96.9 \\
\midrule
\textbf{Ours} & \textbf{0.422} & \underline{0.761} & 5.85 & 2.07 & \textbf{0.844} & \textbf{0.860} & \phantom{000,}97 & \phantom{0}16.0 & \phantom{0}0.75 & 2.97 & \textbf{1.42} & \phantom{0}\textbf{21.7} \\
\bottomrule\end{tabular*}
\par}
\end{table*}

\begin{figure*}[p]
\centering
\includegraphics[width=\textwidth]{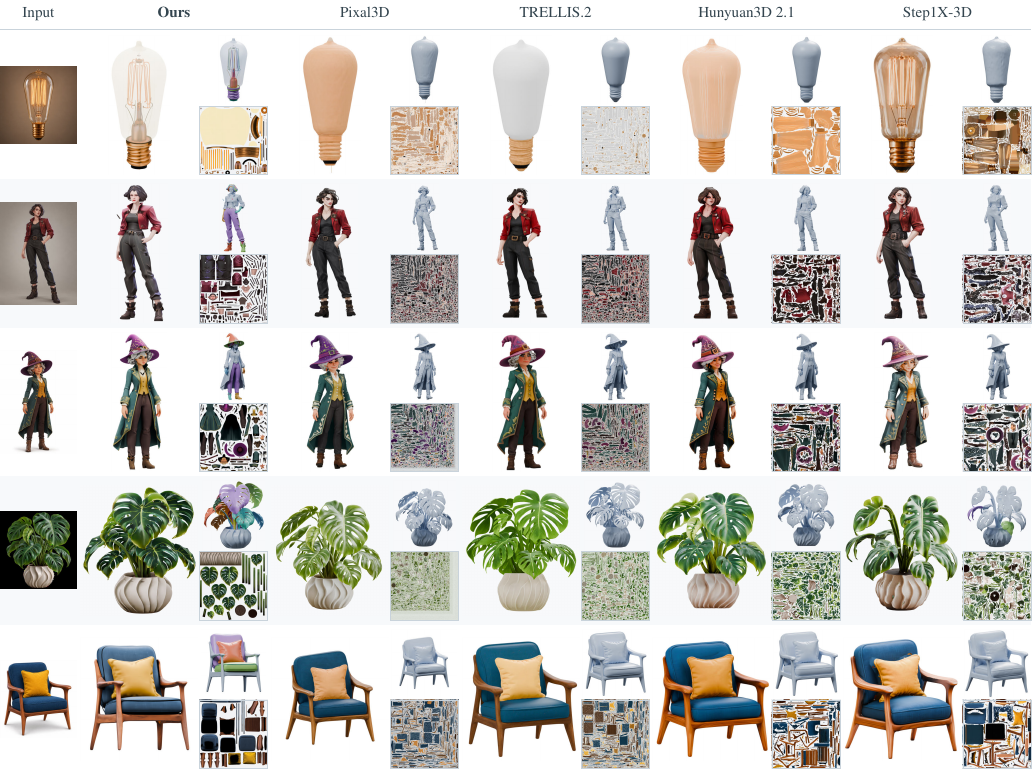}
\caption{\textbf{Generated assets, their parts, and their atlases.} All methods receive the same input image. Each cell shows the textured asset, the same mesh in clay colored by connected component (a mesh fused into one surface has a single color), and its UV atlas. Our assets separate into parts and carry native atlases of large charts. The baselines' atlases, from their released exports, are fragmented.}
\label{fig:qual-generation}
\end{figure*}

\paragraph{Does it look right?}
\looseness=-1
Our generator has the lowest LPIPS against the reference renders and ranks second to Pixal3D in DINOv3 similarity, while TRELLIS.2 leads in FID and KID (\Table{generation-summary}). It also has the highest 3D-shape similarity to the references under Uni3D and ULIP-2~\citep{Zhou2024Uni3D,Xue2024ULIP2}, and it is the fastest from image to mesh (21.7\,s, 1.5--5$\times$ faster than the baselines).

\paragraph{Is it built right?}
Our native atlases consist of a few large charts that follow recognizable regions such as a face or a sleeve: 97 on average, against 489 to about 35,900 for xatlas unwrappings~\citep{YoungXatlas} of the baseline meshes (\Table{generation-summary}). Large charts stretch more (conformal distortion 2.97 against 1.02--1.08), the usual trade-off between fewer seams and lower distortion~\citep{Sheffer2002Seamster}. Parts survive too: colored by connected component, our assets separate into parts, while all but one baseline mesh in \Figure{qual-generation} appears as one component.

\FloatBarrier
\begin{figure}[t]
\centering
\includegraphics[width=\linewidth]{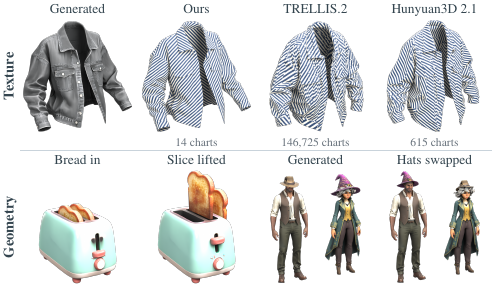}
\caption{\textbf{Editing generated assets.} Top: one pattern image replaces each atlas image, tiled to the same size on each surface. It stays unbroken on our native atlas and breaks on the atlases exported by TRELLIS.2 and Hunyuan3D~2.1. Bottom: separate components of our assets moved as whole pieces. The bread and handle of a toaster are lowered and one slice is lifted out, and two characters exchange hats, one scaled to fit.}
\label{fig:editing}
\end{figure}

\subsection{Editing}
\label{sec:editing}
The structure measured above pays off in editing (\Figure{teaser}b, \Figure{editing}).

\paragraph{Retexturing in 2D.}
We replace the texture image of jackets generated by our model, TRELLIS.2, and Hunyuan3D~2.1 with the same tiling pattern. It runs unbroken across our native atlas (14 charts) and breaks at the chart boundaries of the TRELLIS.2 and Hunyuan3D~2.1 exports (146,725 and 615 charts).

\paragraph{Separate parts.}
Connected components move as whole pieces: we lower the bread and handle of a generated toaster and swap the hats of two characters, scaling one to fit. Nothing is cut, filled, or remeshed.

\subsection{Ablations}
\label{sec:ablations}

\paragraph{Does the metric matter?}
On the same decoded Sketchfab fields and chart boundaries, a uniform grid and an adaptive quadtree at its best setting per asset need 2.9 and 2.3 times our face count to match our mean normal error (the angle between face and field normals), and have 1.7 times our error at equal face count (\Figure{metric-meshing}e). Meshing takes about 8\,s per asset on a node with one H200 GPU.
\begin{table}[t]
\centering
\caption{\textbf{Ablations} on Sketchfab. (a) Differential supervision with 4,096 latent vectors. (b) Stitching by 3D matching and with the boundary heads. (c) Generation with and without Hilbert ordering and RoPE.}
\label{tab:ablations}
\small\setlength{\tabcolsep}{2.5pt}
\renewcommand{\arraystretch}{0.95}
\begin{tabular*}{\linewidth}{@{\extracolsep{\fill}}lcc@{}}
\toprule
\textit{(a) Differential supervision} & CD$\downarrow$ & NC$\uparrow$ \\
\midrule
Without differential supervision & 2.39 & 0.958 \\
Full model & \textbf{0.83} & \textbf{0.985} \\
\midrule
\end{tabular*}\\[-\lineskip]
\begin{tabular*}{\linewidth}{@{\extracolsep{\fill}}l*{6}{c}@{}}
\textit{(b) Cuts joined by} & Prec.$\uparrow$ & Rec.$\uparrow$ & Closed$\downarrow$ & FC$\downarrow$ & FD$\downarrow$ & PGD$\downarrow$ \\
\midrule
3D matching & 95.2 & 89.4 & 11.8 & 5.93 & \textbf{0.37} & 13.1 \\
Boundary heads & \textbf{99.0} & \textbf{90.8} & \textbf{0.9} & \textbf{0.31} & 0.50 & \textbf{11.6} \\
\midrule
\end{tabular*}\\[-\lineskip]
\begin{tabular*}{\linewidth}{@{\extracolsep{\fill}}l*{5}{c}@{}}
\textit{(c) Generation} & LPIPS$\downarrow$ & DINOv3$\uparrow$ & FID$\downarrow$ & Uni3D$\uparrow$ & ULIP-2$\uparrow$ \\
\midrule
Unordered & 0.542 & 0.520 & 29.69 & 0.550 & 0.570 \\
Hilbert + RoPE & \textbf{0.422} & \textbf{0.761} & \textbf{\phantom{0}5.85} & \textbf{0.844} & \textbf{0.860} \\
\bottomrule
\end{tabular*}
\vspace{3pt}
{\footnotesize\raggedright CD and PGD are multiplied by $10^3$. Prec., Rec.: joined cut pairs scored against the reference boundary correspondences, pooled by boundary length. Closed: the share of the reference's open-boundary length that is closed. Precision, recall, Closed, FC, and FD are percentages.\par}
\end{table}

\paragraph{Does differential supervision help?}
With 4,096 latent vectors in both models, it improves Chamfer distance and normal consistency (\Table{ablations}a). The supplementary material shows a reconstruction with and without it (\Figure{s-q-diff}).

\paragraph{Do the boundary heads close cuts?}
With decoded fields and boundary samples fixed, they raise the precision of welded cut pairs over 3D matching alone from 95.2\% to 99.0\% at similar recall (\Table{ablations}b). In the exported meshes, FC falls from 5.93\% to 0.31\%, and the open-boundary length that is incorrectly closed falls from 11.8\% to 0.9\%. FD rises slightly, from 0.37\% to 0.50\%: stitching by proximity also restores reachability through unintended joins, which the heads reject.

\paragraph{Does generation need an atlas order?}
Generators trained on unordered latents produced inconsistent atlas layouts, and removing both Hilbert ordering and RoPE degrades every metric (\Table{ablations}c).

\Needspace{4\baselineskip}
\section{Discussion}
\label{sec:limitations}

\paragraph{Limitations.}
Layered surfaces such as clothing sometimes interpenetrate, some atlas cuts stay unwelded, and small parts are sometimes missing or misplaced. The finite latent budget limits recoverable detail, which scaling latent capacity and model size could mitigate, and the initial contour grid can miss very narrow chart regions. Our charts are large and follow surface regions, at the cost of more stretch than small unwrapped fragments. Training our models requires assets with usable UV maps.

\paragraph{Future work.}
A production asset also needs clean edge flow. Beyond adaptive triangulation, quad layouts learned in the UV domain could produce meshes suited to deformation and animation~\citep{Bommes2009MixedIntegerQuadrangulation}. The appearance field currently predicts albedo and opacity and extends directly to PBR materials and tangent-space normal maps. Our connectivity metrics need point correspondences with a reference surface, so we apply them to reconstruction. Extending them to generated assets, which need not match any reference point by point, would let generation be scored on surface structure as well.

\section{Conclusion}
\label{sec:conclusion}

\af{} represents a textured asset as continuous fields over its UV atlas, with charts joined across cuts. Its autoencoder preserves the asset's surface structure, with geometry close to the best 3D-space autoencoders and the most faithful texture in our comparison, and its generator produces textured assets with native atlases and separable parts. \af{} opens the way to generative models that learn the geometry, materials, and surface structure needed to edit, animate, and reuse 3D assets.

{\small
\bibliographystyle{ieeenat_fullname}
\bibliography{main}
}

\clearpage
\appendix
\setcounter{figure}{0}
\setcounter{table}{0}
\setcounter{equation}{0}
\renewcommand{\thefigure}{S\arabic{figure}}
\renewcommand{\thetable}{S\arabic{table}}
\renewcommand{\theequation}{S\arabic{equation}}
\renewcommand{\theHfigure}{supp.\arabic{figure}}
\renewcommand{\theHtable}{supp.\arabic{table}}
\renewcommand{\theHequation}{supp.\arabic{equation}}

\newcommand{\best}[1]{\textbf{#1}}
\newcommand{\second}[1]{\underline{#1}}

\definecolor{SetU}{HTML}{456780}
\definecolor{SetC}{HTML}{396B60}
\definecolor{SetB}{HTML}{925344}
\definecolor{SetT}{HTML}{74577D}
\newcommand{\setU}{\textcolor{SetU}{\textbf{U}}}
\newcommand{\setC}{\textcolor{SetC}{\textbf{C}}}
\newcommand{\setB}{\textcolor{SetB}{\textbf{B}}}
\newcommand{\setT}{\textcolor{SetT}{\textbf{T}}}
\newcommand{\setO}{\textbf{O}}

\newcommand{\tabgroup}[2]{\multicolumn{#1}{@{}l}{\textbf{#2}}}
\hyphenation{Part-UV Part-Packer}

\makeatletter
\setlength{\@fptop}{0pt}\setlength{\@fpsep}{12pt}\setlength{\@fpbot}{0pt plus 1fil}
\setlength{\@dblfptop}{0pt}\setlength{\@dblfpsep}{12pt}\setlength{\@dblfpbot}{0pt plus 1fil}
\makeatother

\twocolumn[{%
\centering
\pdfbookmark[1]{Supplementary Material}{supp}
{\Large\textbf{\thetitle}\\[0.45em] Supplementary Material\par}
\vspace{1.0em}
}]

\begingroup
\small\hypersetup{hidelinks}
\noindent\textbf{Contents}\par\vspace{3pt}
\newcommand{\suppcontentsline}[2]{\hyperref[#1]{\ref*{#1}.\enspace#2} & \hyperref[#1]{\pageref*{#1}}\\}
\noindent\begin{tabular*}{\linewidth}{@{}l@{\extracolsep{\fill}}r@{}}
\suppcontentsline{sec:s-ref}{Method details}
\suppcontentsline{sec:s-eval}{Evaluation protocol}
\suppcontentsline{sec:s-structure}{Surface structure}
\suppcontentsline{sec:s-accuracy}{Reconstruction accuracy}
\suppcontentsline{sec:s-atlases}{UV atlases}
\suppcontentsline{sec:s-q-ablations}{Ablations}
\suppcontentsline{sec:s-more}{Editing generated assets}
\suppcontentsline{sec:s-q-failures}{Limitations}
\suppcontentsline{sec:s-gallery}{Additional generated assets}
\end{tabular*}
\par\endgroup
\smallskip
\noindent The supplement adds comparisons with PartPacker's autoencoder on surface connectivity (\Sec{s-q-partpacker}) and with PartUV on UV chart organization (\Sec{s-atlases}).
\par\smallskip
\noindent Plain numbers (\Table{reconstruction-summary}, \Figure{qual-generation}, \Sec{export}) refer to the main paper, whereas lettered sections and S-prefixed figures and tables refer to the supplementary material.

\section{Method details}
\label{sec:s-ref}
In this section, we detail the three components of our pipeline: the autoencoder \afvae{} (\Sec{s-ref-vae}), the image-conditioned latent flow generator (\Sec{s-ref-generator}), and the metric-guided mesh construction procedure (\Sec{s-ref-export}).

\subsection{AtlasField-VAE}
\label{sec:s-ref-vae}

\afvae{} encodes a textured mesh and its corresponding atlas into $N{=}4096$ latent vectors of dimension 64.

\paragraph{Inputs.}
The encoder combines uniform, curvature-guided, chart-boundary, and texture-guided samples (\Figure{vae-overview}, \Table{s-ref-inputs}). The targeted sets emphasize sharp geometry, chart boundaries, and fine appearance details. Texture-guided sampling favors regions with strong albedo gradients, including small logos and clothing details.

\begin{table}[!htb]
\centering
\caption{\textbf{Sample sets.} Counts per asset. \setU, \setC, \setB, and \setT{} are surface samples, used as encoder inputs and decoder queries. \setO{} are UV queries with support targets, used by the decoder only.}
\label{tab:s-ref-inputs}
\footnotesize\setlength{\tabcolsep}{0pt}\renewcommand{\arraystretch}{1.06}
\begin{tabular*}{\linewidth}{@{}p{0.21\linewidth}@{\hspace{4pt}}r@{\hspace{7pt}}>{\raggedright\arraybackslash}p{0.625\linewidth}@{}}
\toprule
Set & Samples & Sampling \\
\midrule
Uniform (\setU) & 65,536 & Evenly over occupied $8{\times}8$-pixel cells, at least 32 per chart \\
Curvature (\setC) & 32,768 & A quarter on creases, the rest curvature-weighted~\citep{Chen2025Dora} \\
Boundary (\setB) & 32,768 & Chart contours, with partner UVs and open-boundary labels \\
Texture (\setT) & 32,768 & Albedo-gradient weights $\|\nabla\mathbf a_{\rm RGB}\|^4$ on $2{\times}2$-pixel cells \\
\addlinespace[2pt]
Support (\setO) & 49,152 & 60\% within 2 pixels of a chart boundary, 20\% at 2 to 8 pixels, 20\% farther ($1024^2$ grid) \\
\bottomrule
\end{tabular*}
\end{table}

\paragraph{Encoder.}
To initialize the latent queries, we select $N{=}4096$ anchor points from the uniform sample set via farthest point sampling in normalized 5D $(u, v, x, y, z)$ space, weighting UV and 3D distances equally. The encoder uses these anchor embeddings as initial queries to aggregate the four input sets sequentially through cross-attention blocks interleaved with self-attention (\Figure{architecture}, \Table{s-ref-vae}), predicting the means and shared log-variance of a diagonal Gaussian posterior over the latent set $Z \in \real^{4096\times 64}$.

\paragraph{Decoder.}
A transformer refiner $R$ processes $Z$ once per asset into refined latents $\tilde Z = R(Z)$. The field decoder $D$ then embeds each UV query $\bq=(u,v)$ with Fourier features, cross-attends to $\tilde Z$, and predicts 3D position $\bx$, RGBA appearance $\ba$, and chart support $s$ through separate SIREN heads~\citep{Sitzmann2020SIREN}. For queries along chart boundaries, two additional heads predict the partner UV coordinate $\widehat T(\bq)$ across the cut and an open-boundary logit, which guide seam pairing during mesh construction (\Table{s-ref-export}, step~4).

\begin{table}[!htb]
\centering
\caption{\textbf{\afvae{} architecture.} Attention blocks use width 1024 with 16 heads, MLP ratio 2, GELU, and normalized queries and keys. Block order: \Figure{architecture}.}
\label{tab:s-ref-vae}
\footnotesize\setlength{\tabcolsep}{0pt}\renewcommand{\arraystretch}{1.06}
\begin{tabular*}{\linewidth}{@{}p{0.255\linewidth}@{\hspace{6pt}}>{\raggedright\arraybackslash}p{0.715\linewidth}@{}}
\toprule
Component & Configuration \\
\midrule
Input sample & UV and XYZ as Fourier features (11 and 10 octave frequencies), raw XYZ in $[-1,1]^3$, support $s$, RGB albedo, and opacity \\
Encoder & One self-attention block, then one cross-attention and two self-attention blocks per input set (\setU, \setC, \setB, \setT). Linear posterior read-out \\
Latent set $Z$ & $4096\times64$, diagonal Gaussian posterior with one log-variance shared by all latent vectors \\
Refiner $R$ & Linear projection to 1024 channels, then 8 self-attention blocks \\
Field decoder $D$ & Query: 10 Fourier frequencies of $(u,v)$ and raw $(u,v)$, projected to 1024. One cross-attention block to $\tilde Z$, RMSNorm~\citep{Zhang2019RMSNorm} \\
Field heads & Separate SIREN heads~\citep{Sitzmann2020SIREN} for $\bx$, $\ba$, and $s$, each 5 layers of width 512 with $\omega_0{=}60$ \\
Boundary heads & Shared SIREN neck (4 layers, width 512, $\omega_0{=}60$) with two linear read-outs: the partner UV $\widehat T(\bq)$ through $\tanh$ (the network takes UV rescaled from $[0,1]^2$ to $[-1,1]^2$), and an open-boundary logit \\
\addlinespace[2pt]
Parameters & 190.9M: encoder 109.9M, decoder 81.0M (refiner 67.3M) \\
\bottomrule
\end{tabular*}
\end{table}

\paragraph{Objective.}
We train \afvae{} with the loss objective of \Eqp{objective},
\[
\mathcal L=\mathcal L_{\rm field}+\mathcal L_{\rm diff}+\mathcal L_{\rm bnd}+\lambda_{\rm KL}\mathcal L_{\rm KL},
\]
whose individual terms, sample sets, weights, and warm-up schedules are listed in \Table{s-ref-loss}. Each loss term is averaged within its own sample set before weighting so that larger sample sets do not dominate the gradient.

The field loss $\mathcal L_{\rm field}$ applies $L_1$ supervision to position, appearance, and chart support $s$ at the surface samples, together with support queries (\setO{} in \Table{s-ref-inputs}) concentrated near chart boundaries. The support target $s$ is the signed distance in UV space to the nearest chart boundary, truncated at 0.8\% of the atlas side (8 pixels at $1024^2$ resolution) and scaled to $[-1,1]$.

The differential loss $\mathcal L_{\rm diff}$ supervises surface tangents $\partial_u\bx, \partial_v\bx$ and unit normals $\bn$. Tangents are computed exactly via forward-mode automatic differentiation in 32-bit floating point on at most 4,096 samples per set, using attention derivative kernels adapted from Terminal Velocity Matching~\citep{Zhou2026TerminalVelocityMatching}. Normal supervision is applied to non-degenerate samples whose tangent cross product has a norm above $10^{-4}$. Along cuts, each side is supervised with its own source normal so that sharp creases across seam lines are preserved.

The boundary loss $\mathcal L_{\rm bnd}$ aligns the two sides of each atlas cut and supervises the boundary heads. For each paired boundary segment, we decode both sides of the cut at its endpoints and midpoint and penalize differences in their 3D positions and segment directions, while an anti-collapse term penalizes segments whose extent along the reference direction falls below 10\% of the reference length. We also supervise the boundary heads to predict the partner UV coordinate $\widehat T(\bq)$ across the cut (using a symmetric smooth-$L_1$ loss) and whether the boundary is open (using binary cross-entropy).

\begin{table}[!htb]
\centering
\caption{\textbf{Terms of \Eqp{objective}.} Sets as in \Table{s-ref-inputs}. A ramp $a\to b$ raises the weight linearly to its full value between steps $a$ and $b$.}
\label{tab:s-ref-loss}
\footnotesize\setlength{\tabcolsep}{2.5pt}
\begin{tabular*}{\linewidth}{@{\extracolsep{\fill}}llr@{\hspace{10pt}}l@{}}
\toprule
Term & Sets & Weight & Ramp \\
\midrule
\tabgroup{4}{Field, $\boldsymbol{\mathcal L_{\rm field}}$} \\
Position $L_1$ & \setU,\,\setC,\,\setB & 3 & --- \\
Support $L_1$ & \setU,\,\setC & 1 & --- \\
Support $L_1$ & \setB,\,\setO & 3 & --- \\
RGB / opacity $L_1$ & \setU,\,\setC,\,\setB,\,\setT & 1 each & --- \\
\addlinespace[3pt]
\tabgroup{4}{Differential, $\boldsymbol{\mathcal L_{\rm diff}}$} \\
Normal, $1-\bn^\top\bn^*$ & \setU,\,\setC & 0.25 & 20K$\to$55K \\
Tangents, smooth $L_1$, $\beta{=}0.05$ & \setU,\,\setC,\,\setB & 0.1 & 20K$\to$55K \\
Normals on both sides of a cut & \setB & 0.25 & 20K$\to$55K \\
\addlinespace[3pt]
\tabgroup{4}{Boundary, $\boldsymbol{\mathcal L_{\rm bnd}}$} \\
Paired-point position $L_1$ & \setB & 1 & --- \\
Cut-segment position, ends and middle & \setB & 1 & 0$\to$20K \\
Cut-segment direction & \setB & 0.1 & 10K$\to$40K \\
Cut-segment anti-collapse (10\%) & \setB & 0.1 & 10K$\to$40K \\
Partner UV, smooth $L_1$, $\beta{=}0.1$ & \setB & 1+1 & 0$\to$5K \\
\quad in both directions & & & \\
Open boundary, binary cross-entropy & \setB & 0.15 & 0$\to$5K \\
\quad with label smoothing 0.05 & & & \\
\addlinespace[3pt]
\tabgroup{4}{KL, $\boldsymbol{\lambda_{\rm KL}\mathcal L_{\rm KL}}$} \\
Per latent dimension & & 0.02 & 0$\to$5K \\
\bottomrule
\end{tabular*}
\end{table}

\paragraph{Training.}
Both \afvae{} and the flow generator are trained from scratch in bfloat16 precision with a hybrid Muon--AdamW optimizer: Muon~\citep{Jordan2024Muon} updates 2D weight matrices with steps scaled to match AdamW's RMS update norm, while AdamW~\citep{Loshchilov2019AdamW} updates the remaining parameters, such as biases and normalization parameters (\Table{s-ref-optim}). Muon uses Nesterov momentum 0.95. We clip global gradient norms at 1.0 and maintain an exponential moving average (EMA) of the weights with decay 0.9999 for all evaluations.

\begin{table}[!htb]
\centering
\caption{\textbf{Optimization.} Settings of both models.}
\label{tab:s-ref-optim}
\footnotesize\setlength{\tabcolsep}{3pt}
\begin{tabular*}{\linewidth}{@{\extracolsep{\fill}}lll@{}}
\toprule
& \afvae{} & Generator \\
\midrule
Training steps & 651K & 810K \\
Batch size & 96 & 160 \\
GPUs & 24 H200 & 16 H200 \\
Peak learning rate & $10^{-4}$ & $10^{-4}$ \\
Linear warm-up & 5K steps from $10^{-6}$ & 3K steps from $10^{-8}$ \\
Rate halved at step & 100K, 200K & 200K, 400K \\
Muon weight decay & $10^{-1}$ & $10^{-3}$ \\
AdamW $\beta$ & $(0.9,0.999)$ & $(0.9,0.99)$ \\
AdamW weight decay & $10^{-2}$ & $10^{-3}$ \\
\bottomrule
\end{tabular*}
\end{table}

\subsection{Latent flow generator}
\label{sec:s-ref-generator}

\begin{figure*}[t]
\centering
\includegraphics[width=.87\textwidth]{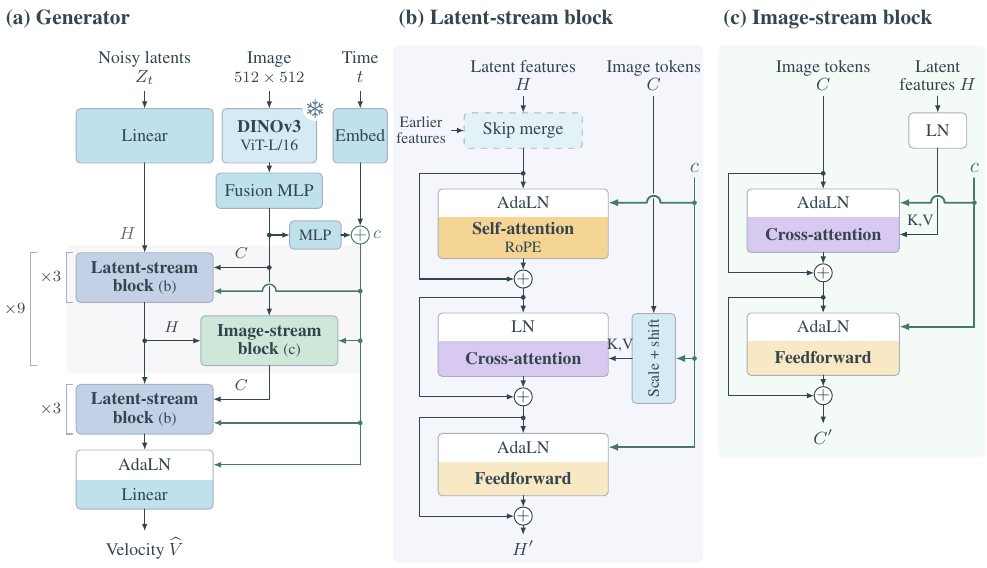}
\caption{\textbf{Image-conditioned flow transformer.} Nine stages of three latent-stream blocks and one image-stream block are followed by three latent-stream blocks. Repetitions use separate weights. The dashed skip merge in (b) concatenates the input of each of the last 15 latent blocks with the output of its mirrored earlier block, then applies a linear projection and LayerNorm. Green lines carry the shared condition $c$ to the adaptive normalizations and the image-token affine transformation. The snowflake marks frozen DINOv3, whose layers 6, 12, 18, and 24 supply the fusion MLP.}
\label{fig:s-generator}
\end{figure*}

\begin{figure}[!htb]
\centering
\includegraphics[width=74mm]{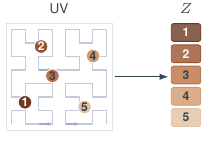}
\caption{\textbf{Hilbert order.} UV anchors along the Hilbert curve (left) and the latent sequence $Z$ (right). Numbers and colors show the sequence rank.}
\label{fig:s-hilbert}
\end{figure}

The generator models the latent set as an ordered sequence of $N{=}4096$ latent vectors. Training latents are sorted by the 1D Hilbert traversal index of their encoder UV anchors on a $1024^2$ grid (\Figure{s-hilbert}), while 1D rotary positional embeddings (RoPE)~\citep{Su2024RoFormer} encode sequence rank in latent self-attention. The anchors are needed only to order the training latents. At generation time, the sampled sequence is decoded directly, without anchors.

\paragraph{Architecture.}
An image-conditioned flow transformer predicts velocities for the ordered latents. It is a two-stream variant of the multimodal diffusion transformer~\citep{Esser2024SD3} of \Sec{generation}: separate latent and image streams exchange information through cross-attention (\Figure{s-generator}). Features from four layers of a frozen DINOv3 ViT-L/16 initialize the image stream through a fusion MLP. Three latent-stream blocks precede each image-stream block, and the latent blocks and their long skip connections follow Hunyuan-DiT~\citep{Li2024HunyuanDiT}.

\begin{table}[!t]
\centering
\caption{\textbf{Generator configuration, training, and sampling.} Latent-stream and image-stream blocks as in \Figure{s-generator}.}
\label{tab:s-ref-generator}
\footnotesize\setlength{\tabcolsep}{0pt}\renewcommand{\arraystretch}{0.92}
\begin{tabular*}{\linewidth}{@{}p{0.295\linewidth}@{\hspace{6pt}}>{\raggedright\arraybackslash}p{0.675\linewidth}@{}}
\toprule
\tabgroup{2}{Image conditioning} \\
Input image & $512\times512$, composited on black \\
Image encoder & Frozen DINOv3 ViT-L/16, layers 6, 12, 18, and 24 \\
Fusion MLP & Hidden width 2048 between LayerNorms \\
\addlinespace[1.5pt]
\tabgroup{2}{Transformer} \\
Latent vectors & $4096\times64$, normalized per channel, in Hilbert order \\
Latent-stream blocks & 30, with 12 heads and feedforward width 6144 \\
Image-stream blocks & 9, after latent-stream blocks 3, 6, \dots, 27, with 8 heads and feedforward width 4096 \\
Attention & 128 channels per head, normalized queries and keys, 1D RoPE in latent self-attention only \\
Parameters & Backbone 1,324.4M, fusion MLP 10.5M. With the 81.0M \afvae{} decoder, these give the 1.42B of \Table{generation-summary}, which excludes the frozen DINOv3 and the \afvae{} encoder \\
\addlinespace[1.5pt]
\tabgroup{2}{Training} \\
Time $t$ & Uniform, shifted toward noise by $t\leftarrow0.76\,t/(1-0.24\,t)$. Half of the samples are drawn from this distribution restricted to $[0.038,0.336]$ \\
Augmentation & Scale 0.86 to 1.14, translation up to 12 pixels, color jitter \\
Condition dropout & Probability 0.1 \\
\addlinespace[1.5pt]
\tabgroup{2}{Sampling} \\
Solver & Heun, 99 steps over 100 uniform time points, 198 network evaluations \\
Guidance scale & 8.5 \\
\bottomrule
\end{tabular*}
\end{table}

\paragraph{Conditioning.}
A shared conditioning vector $c$ combines the time embedding with an MLP projection of the fused DINOv3 class and four register tokens. It controls adaptive normalization with residual gates and the affine transformation of the image tokens through shared projections with learned per-block offsets, as in PixArt-$\alpha$~\citep{Chen2024PixArtAlpha}. Latent-stream cross-attention has no residual gate.

\paragraph{Training and sampling.}
Training latents $Z_1$ are encoded once with the frozen EMA weights of \afvae{} and normalized per channel. Following flow matching~\citep{Lipman2023FlowMatching,Liu2023RectifiedFlow}, the network is trained with mean squared error to regress the velocity of the linear path $Z_t=(1-t)Z_0+tZ_1$ from Gaussian noise $Z_0$ to data $Z_1$, with conditioning renders augmented and randomly dropped for classifier-free guidance~\citep{Ho2022CFG} (\Table{s-ref-generator}). At inference, we sample with Heun's second-order solver~\citep{Karras2022EDM} and classifier-free guidance. We undo the channel normalization before passing the generated sequence to the frozen \afvae{} decoder, which predicts the continuous fields and boundary correspondences used for mesh construction.

\begin{table*}[t]
\centering
\caption{\textbf{Mesh construction in execution order.} $L$: bounding-box diagonal of the decoded surface. px: pixels of the $2048^2$ UV grid. $\theta$, $\varepsilon$, $h_{\max}$: tolerances of \Eqp{meshing-metric}.}
\label{tab:s-ref-export}
\footnotesize\setlength{\tabcolsep}{0pt}\renewcommand{\arraystretch}{1.05}
\begin{tabular*}{\linewidth}{@{}p{0.115\linewidth}@{\hspace{6pt}}>{\raggedright\arraybackslash}p{0.415\linewidth}@{\hspace{8pt}}>{\raggedright\arraybackslash}p{0.435\linewidth}@{}}
\toprule
Step & Operation & Settings \\
\midrule
1.~Support & Sample $s$ on the UV grid, trace its zero contours with marching squares, and refine the crossings by root finding & $2048^2$ grid \\\addlinespace[2pt]
2.~Metric & Evaluate the metric $M$ of \Eqp{meshing-metric} on each chart and smooth it & $\theta=10^\circ$, $\varepsilon=2\times10^{-4}L$, $h_{\max}=L/32$. 8 smoothing passes per chart. UV edges ${\ge}0.5$\,px \\\addlinespace[2pt]
3.~Contours & Simplify the contours with Ramer--Douglas--Peucker (RDP)~\citep{Ramer1972PolygonalApproximation,Douglas1973LineSimplification}, then remove further vertices where the new chord stays within the tolerances & RDP at $0.05\varepsilon$ and 0.05\,px. A vertex is removed only if the new chord is ${\le}1$ long under $M$, within $\varepsilon$ and 2\,px, and its normals turn by ${<}\theta/2$ \\\addlinespace[2pt]
4.~Pairing & Match boundary samples to mutual nearest neighbors in 3D on the chart containing $\widehat T(\bq)$ or the nearest chart. Reject short, distant, or predicted-open matches, then extend the remaining segments to junctions & \emph{Search:} samples every $2\varepsilon$, radius $60\varepsilon$, nearest chart within 8\,px, reciprocal within 10 samples. \newline \emph{Kept:} length ${\ge}20\varepsilon$ and median gap ${\le}8\varepsilon$. \newline \emph{Dropped:} predicted open on ${>}50\%$ of the length. \newline \emph{Extended:} by ${\le}20\varepsilon$ to junctions, ends joined within $5\varepsilon$ \\\addlinespace[2pt]
5.~Boundaries & Place one vertex sequence on both sides of each paired cut and move it in UV toward the shared 3D curve & Moved ${\le}2$\,px \\\addlinespace[2pt]
6.~Interiors & Triangulate each chart by constrained Delaunay on its boundary and a site lattice, then adapt the interior with MMG2D~\citep{Dapogny2014MMG} & $256^2$ site lattice. 1 adaptation, 4 flip, and 3 smoothing passes \\\addlinespace[2pt]
7.~Welding & Weld the paired boundaries and bridge remaining gaps by checked triangle strips. Unpaired boundaries stay open & Welded within $4\varepsilon$ ($8\varepsilon$ where sides overlap) \\\addlinespace[2pt]
8.~Texture & Bake $\ba$ into the atlas, with one render vertex per chart side and one position identity per welded vertex & $2048^2$ RGBA, 8\,px gutter. Matte double-sided material, opaque, alpha-masked, or blended per face \\
\bottomrule
\end{tabular*}
\end{table*}

\Needspace{6\baselineskip}
\subsection{Mesh construction}
\label{sec:s-ref-export}

Mesh construction begins with the chart boundaries. We trace and refine them, match corresponding cuts, and hold the aligned boundaries fixed while adapting the chart interiors. The Riemannian metric of \Eqp{meshing-metric} converts the tolerances on normal turn, midpoint gap, and surface length into local triangle sizes and directions. \Table{s-ref-export} lists the steps and their settings. The tolerances $\theta$ and $\varepsilon$ enter both the contour simplification (step 3) and the interior metric (step 2). Before welding, vertex positions and normals are evaluated from the decoded field.

\paragraph{Junctions.}
Along a chart boundary, the partner chart can change at a junction. We use $\widehat T(\bq)$ to identify the partner chart and split matched boundary segments where that partner changes. Adjacent matches are extended to a shared junction and welded when they satisfy the distance tolerances of \Table{s-ref-export}, steps~4 and~7.

\paragraph{Grid and quadtree comparison.}
For \Figure{metric-meshing}e, the uniform grid, the adaptive quadtree, and our mesher triangulate the same decoded Sketchfab fields inside our chart boundaries. The grid runs at $256^2$ to $2048^2$ and at our face count, the quadtree at four lattice settings, and our mesher with $\theta$ and $\varepsilon$ scaled by 0.125, 0.25, 0.5, 1, 2, and 4. The normal error is the angle between face and field normals, averaged over 300,000 points sampled on each mesh. Error and face count are divided by those of our default mesh of the same asset, and the quadtree takes its best setting per asset. The curves show the median and interquartile range over assets.

\FloatBarrier

\section{Evaluation protocol}
\label{sec:s-eval}

This section gives the protocol behind \Table{reconstruction-summary} and \Table{generation-summary}, and \Table{s-eval-settings} collects its settings. As in the paper, FC and FD are the false-connection and false-disconnection rates, and PGD is the paired geodesic distortion.

\begin{table}[!htb]
\centering
\caption{\textbf{Evaluation settings.} $L$: bounding-box diagonal of the reference.}
\label{tab:s-eval-settings}
\footnotesize\setlength{\tabcolsep}{0pt}\renewcommand{\arraystretch}{1.06}
\begin{tabular*}{\linewidth}{@{}p{0.345\linewidth}@{\hspace{6pt}}>{\raggedright\arraybackslash}p{0.625\linewidth}@{}}
\toprule
\tabgroup{2}{Geometry (CD, NC)} \\
Normalization & Centered on the reference's bounding box, divided by its largest extent, no fitted alignment \\
Samples & $10^6$ area-uniform points per surface, interior surfaces included \\
\addlinespace[3pt]
\tabgroup{2}{Correspondence and surface structure (Cov., FC, FD, PGD)} \\
Samples & 4,096 area-uniform points on the reference and 4,096 on the reconstruction \\
Match radius & $0.03L$ \\
Competing-sheet margin & $0.001L$ \\
Return tolerance & $0.005L$ \\
PGD points & The first 256 points drawn on the reference \\
Minimum pair distance & $0.02L$ on the reference \\
$\delta$ of \Eqp{paired-geodesic-distortion} & $10^{-6}$ \\
Heat method & Time coefficient 1, edges at most $0.004L$ \\
\addlinespace[3pt]
\tabgroup{2}{Appearance (LPIPS)} \\
Renders & $512^2$ from 49 cameras: the conditioning view, 8 structured views, and 40 upper-hemisphere Hammersley views \\
Passes & Unlit base color with opacity, and shaded with each method's own material under the same lights \\
\addlinespace[3pt]
\tabgroup{2}{Generation} \\
Renders & The 49 cameras, shaded pass, composited over black for feature extraction \\
LPIPS & VGG, same-view pairs over the foreground intersection \\
DINOv3 & Cosine of normalized ViT-L/16 class tokens, same-view pairs \\
FID, KID & Inception-v3 pool3 features pooled over all renders. KID is the mean over 100 random draws of 1,000 generated and 1,000 reference views \\
Uni3D, ULIP-2 & 10,000 colored surface points per shape, scaled to the unit sphere \\
Time & Median wall time from input image to saved textured mesh on one H200 GPU \\
\bottomrule
\end{tabular*}
\end{table}

\subsection{Geometry and appearance}
\label{sec:s-ref-geometry}

\paragraph{Chamfer distance and normal consistency.}
Both meshes are placed in the normalized frame of the reference, and we sample points with their face normals on each surface (\Table{s-eval-settings}). With $d_{A\to B}$ the mean distance from the points of $A$ to their nearest points of $B$, $\mathrm{CD}=\tfrac12(d_{\mathrm{rec}\to\mathrm{ref}}+d_{\mathrm{ref}\to\mathrm{rec}})$, unsquared. NC averages $|\bn^\top\bn'|$ over the same nearest-neighbor pairs, both ways, unsigned because artist meshes contain single-sided sheets of arbitrary orientation.

\paragraph{Appearance.}
Reference and texture-reconstructing methods are rendered with the cameras and the two passes listed in \Table{s-eval-settings}. VGG LPIPS~\citep{Zhang2018LPIPS} is averaged over the foreground intersection, views, and assets.

\subsection{Surface-structure metrics}
\label{sec:s-ref-metrics}

\begin{figure}[!htb]
\centering
\includegraphics[width=\linewidth]{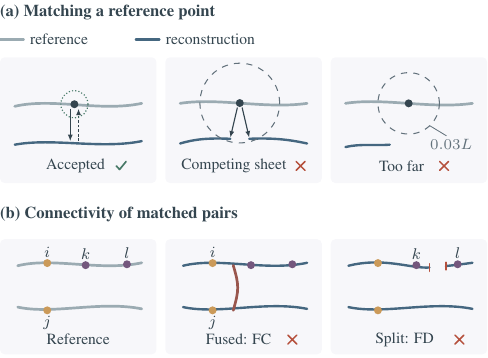}
\caption{\textbf{Correspondence checks and connectivity errors.} Cross-sections, not to scale. (a)~An accepted match, a match rejected for a competing sheet, and no reconstruction within the match radius. (b)~A bridge joins $i$ and $j$ (FC), and a cut separates $k$ and $l$ (FD).}
\label{fig:s-eval-schematic}
\end{figure}

\paragraph{Correspondence and coverage.}
Distances here are relative to the reference's bounding-box diagonal $L$. We draw 4,096 area-uniform points on the reference (forward, with a fixed seed per asset shared across methods) and 4,096 on the reconstruction (reverse). The \emph{unambiguous matches} of \Sec{metrics} are nearest-surface projections that pass three geometric checks: the projected point is within $0.03L$, neither the forward nor the return projection has a competing sheet, and the return point lies on the original component within $0.005L$ of the source point. In \Figure{s-eval-schematic}a, solid arrows project to the reconstruction, the dashed arrow returns to the reference, and the dotted green circle marks the return tolerance.

We search for competing sheets within the nearest-surface distance plus $0.001L$. A triangle in this range competes if it belongs to another component. On the same component, it must share no vertex with the nearest triangle, and its closest point must lie in its interior. For the return projection, the search radius is extended to the distance to the source point, plus the same margin. With $n_{\rm f}$ and $n_{\rm r}$ accepted forward and reverse points, $\mathrm{Cov.}=100\,(n_{\rm f}+n_{\rm r})/8192$.

This is the \emph{Cov.} reported under Reconstruction in \Table{reconstruction-summary} and used alongside FC, FD, and PGD. It estimates the fraction of surface area with an accepted match within each asset, averaged over both directions. The table reports the mean of these per-asset percentages, with equal weight per asset.

\paragraph{FC and FD.}
As in \Sec{metrics}, two points are connected when a path of mesh edges joins them. FC and FD use all unordered pairs of accepted forward points (\Figure{s-eval-schematic}b), normalized by the reference-disconnected and reference-connected pairs, respectively (\Sec{metrics}). Both rates lie in $[0,1]$ and are reported as percentages in the paper and here. An empty reference class leaves a rate undefined, as for FC on a single-component reference. Area-uniform sampling weights the rates by the surface regions involved.

\paragraph{PGD.}
\Eqp{paired-geodesic-distortion} is evaluated on the first 256 forward points, selected before correspondence filtering, with $\delta=10^{-6}$. These give up to 32,640 point pairs. A pair is used if both points are accepted, are connected on both surfaces, and are at least $0.02L$ apart on the reference. The two directed distances of a pair are averaged. An asset receives a PGD score if at least 32 pairs are used and the distance solve succeeds for at least 99\% of its connected pairs on each surface.

The heat method~\citep{Crane2017HeatMethod} uses robust intrinsic operators~\citep{Sharp2019GeometryCentral} and is solved per component. Conforming edge subdivision first shortens the edges while retaining the same polyhedral surface. The reference is never decimated. For large reconstructed components, the computational mesh is simplified toward $10^6$ faces. This step protects query triangles and their vertex neighborhoods and checks connectivity and singular incidence. Correspondence, coverage, FC, and FD use the original prepared meshes.

\paragraph{Aggregation.}
Each structural metric of \Table{reconstruction-summary} is averaged over the same assets for every method, with equal weight per asset. No minimum coverage threshold is applied, and coverage is reported alongside the structural scores.

\paragraph{Sanity checks.}
On constructed test edits, a bridge between two sheets gives FC $=100\%$, a cut through one sheet gives FD $=49.97\%$, and a shortcut across a U-shaped strip preserves connectivity and raises PGD.

\subsection{Compared methods, data, and generation}
\label{sec:s-ref-eval}

\begin{table}[!htb]
\centering
\caption{\textbf{Reconstruction methods compared.} Each baseline row gives the released inference and extraction procedure of the method. No output is aligned afterwards. Parameters and latent sizes of the \Table{reconstruction-summary} methods: \Table{s-q-capacity}.}
\label{tab:s-ref-baselines}
\footnotesize\setlength{\tabcolsep}{0pt}\renewcommand{\arraystretch}{1.06}
\begin{tabular*}{\linewidth}{@{}p{0.245\linewidth}@{\hspace{6pt}}>{\raggedright\arraybackslash}p{0.725\linewidth}@{}}
\toprule
Method & Input, latent, and mesh extraction \\
\midrule
TRELLIS.2 & Sparse voxels at $1024^3$. Sparse latent. Direct mesh decoding, texture from its material autoencoder \\
Hunyuan3D 2.1 & 81,920 points with face normals and sharp-edge flags. Vector set. Marching cubes on a $512^3$ octree \\
Dora-VAE v1.1 & Watertight remesh ($256^3$ unsigned distance, largest component kept), uniform and sharp-edge points. Vector set. Dual marching cubes at $1024^3$ \\
SparseFlex & 819,200 surface points (TripoSF model). Sparse octree at $256^3$. FlexiCubes \\
PartPacker & Parts packed into two volumes by its released packer. One vector set per volume. Its mesh extraction at $512^3$ and post-processing. The two volumes are decoded separately and keep their mesh connectivity (\Sec{s-q-partpacker} only) \\
GIMDiffusion & Geometry and albedo images of our atlas at $768^2$. One image autoencoder each. Grid mesh, no stitching \\
Omages & Repack, bake to $1024^2$, pool to a $64^2$ multi-chart image. Grid mesh \\
\addlinespace[2pt]
\textbf{Ours} & Sample sets of the mesh and its atlas (\Table{s-ref-inputs}). Latent set of $4096\times64$. Mesh construction of \Table{s-ref-export} \\
\bottomrule
\end{tabular*}
\end{table}

\Table{s-ref-baselines} lists the six reconstruction baselines of \Table{reconstruction-summary}, the PartPacker autoencoder evaluated in \Sec{s-q-partpacker}, and ours. For Dora-VAE and Hunyuan3D~2.1, the two 3D-space autoencoders with the largest CD in \Table{reconstruction-summary}, the median ratio of reconstructed to reference extent is 1.002 and 0.996, and the median center offset is $0.003L$ to $0.006L$. These checks do not indicate a systematic scale or centering mismatch.

\paragraph{Data.}
We train on the TexVerse assets and BEDLAM characters of \Sec{experiments}. The Sketchfab test set consists of assets published on Sketchfab after 11 August 2025, the release date of TexVerse, that we collected directly from Sketchfab and held out from training. Toys4K is not part of the training data. For test assets, as in training, small regions with invalid UVs are re-unwrapped with xatlas~\citep{YoungXatlas}.

\paragraph{Generation and timing.}
Image-to-3D baselines run their released pipelines and are evaluated in a common upright frame. Pixal3D is run from its public release, which builds on the TRELLIS.2 backbone. The baseline meshes are exported at the face targets of these pipelines: 40K triangles for Hunyuan3D~2.1, 50K for Step1X-3D, 100K for TripoSG, and 1M for TRELLIS.2 and Pixal3D. Ours have 167K on average. Generated asset and reference are rendered in the shaded pass with the cameras of the appearance protocol. LPIPS and DINOv3 similarity compare same-view renders and are averaged over views and then assets. FID~\citep{Heusel2017FID} and KID~\citep{Binkowski2018KID} pool features over all renders, and Uni3D and ULIP-2 take the cosine similarity of point-cloud embeddings (\Table{s-eval-settings}). For \af{}, sampling the latent set takes about half of the 21.7\,s of \Table{generation-summary}. Decoding, meshing, and baking account for the rest.

\paragraph{Synthetic images.}
The synthetic images of \Sec{experiments} have no reference asset, so Uni3D and ULIP-2 compare each generated mesh with its conditioning image (\Table{s-synthetic}). Each score averages three farthest-point samples of 10,000 colored surface points. Our meshes achieve the highest mean similarity under both encoders.

\begin{table}[!htb]
\centering
\caption{\textbf{Image-to-shape similarity.} Cosine similarity on the 126 synthetic-image inputs for which every method produced an output. Methods as in \Table{generation-summary}; TripoSG uses MV-Adapter.}
\label{tab:s-synthetic}
\footnotesize\setlength{\tabcolsep}{1.2pt}\renewcommand{\arraystretch}{1.06}
\begin{tabular*}{\linewidth}{@{\extracolsep{\fill}}lrrrrrr@{}}
\toprule
 & TRELLIS.2 & \shortstack{Hunyuan\\3D 2.1} & Step1X-3D & TripoSG & Pixal3D & Ours \\
\midrule
Uni3D$\uparrow$ & 0.358 & 0.355 & 0.357 & 0.356 & \second{0.359} & \best{0.362} \\
ULIP-2$\uparrow$ & 0.410 & 0.408 & 0.410 & \second{0.414} & 0.408 & \best{0.421} \\
\bottomrule
\end{tabular*}
\end{table}

\FloatBarrier

\section{Surface structure}
\label{sec:s-structure}

We examine the surface-structure results of \Table{reconstruction-summary} through per-asset statistics, reference-mesh controls for PGD, and a comparison with a part-level generator.

FC and FD must be read together: fusing components can lower FD by introducing unintended paths. In \Table{reconstruction-summary}, TRELLIS.2 has an FD below 0.001\% on Sketchfab with an FC of 90.71\%. PGD measures distance distortion for eligible pairs that remain connected on both surfaces, and FD counts the disconnections.

\paragraph{Per-asset rates.}
The per-asset medians show the same pattern as the means of \Table{reconstruction-summary}: our median FC and FD are 0 on both test sets. The median FC of the 3D-space autoencoders of \Table{reconstruction-summary} is 98--100\%, and the median FD of the raster-atlas methods is 61--75\%.

\subsection{Geodesic distortion and remeshing}
\label{sec:s-q-ceiling}

\begin{figure}[!htb]
\centering
\includegraphics[width=\linewidth]{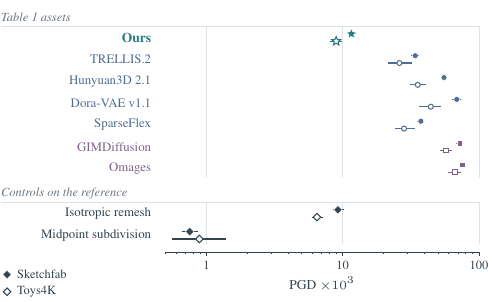}
\caption{\textbf{PGD of the methods of \Table{reconstruction-summary} and of two controls on the reference.} Means, log axis, 95\% bootstrap intervals over 2,000 asset resamples. Top: the rows of \Table{reconstruction-summary}. Bottom: the reference after isotropic remeshing and after midpoint subdivision.}
\label{fig:s-q-ceiling}
\end{figure}

Two controls help distinguish reconstruction distortion from the effects of triangulation (\Figure{s-q-ceiling}). Midpoint subdivision splits each reference triangle into four without changing the represented surface. Its PGD measures the numerical variation under this change of discretization. Isotropic remeshing~\citep{Botsch2004Remeshing} retains every component but allows surface deviation up to $0.002L$ ($L$: bounding-box diagonal), so its PGD also includes geometric changes caused by remeshing.

Our PGD is 1.3 times that of the isotropic remesh on Sketchfab and 1.4 times on Toys4K, and the best baseline is about 2.9 times ours on both sets. Subdivision alone gives PGD below 1 on both sets ($\times10^3$).

\subsection{Comparison with a part-level generator}
\label{sec:s-q-partpacker}

\begin{figure*}[t]
\centering
\includegraphics[width=.91\textwidth]{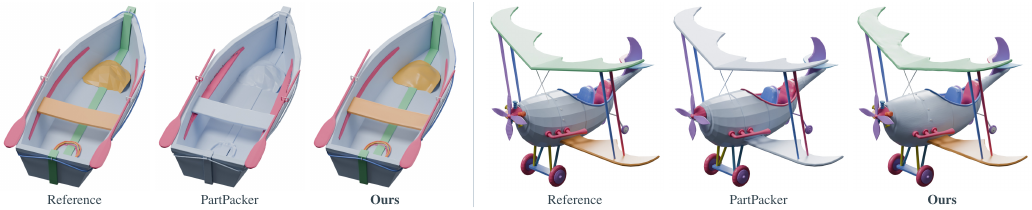}
\caption{\textbf{PartPacker fuses parts that our reconstruction keeps apart.} A boat from Sketchfab and a biplane from Toys4K: reference, PartPacker, and ours. A reconstructed component takes the color of the reference component it mostly covers, and parts that were joined therefore share one color. On the boat, PartPacker joins the hull, the bench, the keel plank, the sack, and the ropes, while the oars stay separate. On the biplane it joins the fuselage and both wings.}
\label{fig:s-q-partpacker}
\end{figure*}

\begin{table}[!htb]
\centering
\caption{\textbf{PartPacker and ours on the metrics of \Table{reconstruction-summary}.} Assets of \Table{reconstruction-summary} for which PartPacker has a valid score. Units as in \Table{reconstruction-summary}.}
\label{tab:s-q-partpacker}
\footnotesize\setlength{\tabcolsep}{3.0pt}
\begin{tabular*}{\linewidth}{@{\extracolsep{\fill}}llrrrrrr@{}}
\toprule
 & Method & CD$\downarrow$ & NC$\uparrow$ & Cov.$\uparrow$ & FC$\downarrow$ & FD$\downarrow$ & PGD$\downarrow$ \\
\midrule
Sketchfab & PartPacker & 2.27 & 0.968 & 90.6 & 22.48 & \best{0.31} & 25.9 \\
 & Ours & \best{0.83} & \best{0.985} & \best{93.5} & \best{0.31} & 0.49 & \best{11.5} \\
\addlinespace[2pt]
Toys4K & PartPacker & 1.19 & 0.984 & 95.8 & 18.72 & \best{0.14} & 17.6 \\
 & Ours & \best{0.81} & \best{0.989} & \best{96.4} & \best{0.78} & 0.82 & \best{8.8} \\
\bottomrule
\end{tabular*}
\end{table}

PartPacker~\citep{Tang2025PartPacker} is a generator specialized for part-level output: its packer distributes the parts of an object over two volumes and seeks to put touching parts in different ones. We evaluate its released autoencoder (\Table{s-ref-baselines}) with the metrics of \Table{reconstruction-summary} (\Table{s-q-partpacker}, \Figure{s-q-partpacker}). PartPacker's reconstructions join about a fifth of the point pairs that the reference keeps on separate components, and ours fewer than 1\% on the same assets. On the boat of \Figure{s-q-partpacker}, the packed parts still form the 26 components of the reference before encoding, and 6 remain after reconstruction and mesh extraction, against 26 in ours. In \Table{reconstruction-summary}, the 3D-space autoencoders join 83\% or more. PartPacker has a lower FD alongside its substantially higher FC, as expected when components are fused. Its PGD is about twice ours, and its mean CD is 1.5 to 2.7 times ours. The PartPacker autoencoder has 340M parameters, 1.8 times ours.

\section{Reconstruction accuracy}
\label{sec:s-accuracy}

\begin{table}[!htb]
\centering
\caption{\textbf{Chamfer distance by direction.} Assets of \Table{reconstruction-summary}, $\times10^3$. The mean of the two directions is the CD of \Table{reconstruction-summary}. Rec$\to$ref: mean distance from reconstruction samples to their nearest reference samples. Ref$\to$rec: the reverse. Med.: median over assets of the CD.}
\label{tab:s-q-chamfer}
\footnotesize\setlength{\tabcolsep}{2.2pt}
\begin{tabular*}{\linewidth}{@{\extracolsep{\fill}}lrrrrrr@{}}
\toprule
 & \multicolumn{3}{c}{Sketchfab} & \multicolumn{3}{c}{Toys4K} \\
\cmidrule(lr){2-4}\cmidrule(l){5-7}
Method & rec$\to$ref & ref$\to$rec & Med. & rec$\to$ref & ref$\to$rec & Med. \\
\midrule
TRELLIS.2 & \best{0.63} & \best{0.63} & \best{0.61} & \best{0.65} & \best{0.65} & \best{0.64} \\
Hunyuan3D 2.1 & 28.20 & 11.80 & 8.71 & 21.23 & 4.12 & 8.78 \\
Dora-VAE v1.1 & 3.79 & 15.06 & 4.11 & 3.62 & 5.20 & 3.75 \\
SparseFlex & 0.71 & 0.76 & 0.71 & 0.69 & 0.71 & 0.69 \\
GIMDiffusion & 2.15 & 2.38 & 2.02 & 2.15 & 2.47 & 2.05 \\
Omages & 14.47 & 17.63 & 2.19 & 3.50 & 8.81 & 2.20 \\
Ours & 0.83 & 0.83 & 0.80 & 0.82 & 0.82 & 0.78 \\
\bottomrule
\end{tabular*}
\end{table}

\paragraph{Chamfer distance by direction.}
\Table{s-q-chamfer} separates the two directions of Chamfer distance to distinguish uncovered reference regions from reconstructed surface away from the reference. The directions are close for TRELLIS.2, SparseFlex, GIMDiffusion, and ours. Reference-to-reconstruction distance is larger for Dora-VAE and Omages, with the reverse imbalance for Hunyuan3D~2.1.

\begin{table}[!htb]
\centering
\caption{\textbf{Model capacity.} Learned parameters and latent scalars per asset. Omages stores a multi-chart image, not a learned latent. Configurations: \Sec{s-ref-eval}.}
\label{tab:s-q-capacity}
\footnotesize\setlength{\tabcolsep}{2.4pt}
\begin{tabular*}{\linewidth}{@{\extracolsep{\fill}}lrrl@{}}
\toprule
Method & Params (M) & Latent & Encodes \\
\midrule
TRELLIS.2 & 1,657 & 284K & Geometry; material (2nd VAE) \\
Hunyuan3D 2.1 & 328 & 262K & Geometry \\
Dora-VAE v1.1 & 192 & 131K & Geometry \\
SparseFlex & 179 & 1,456K & Geometry \\
GIMDiffusion & 167 & 111K & Geometry; albedo (2nd VAE) \\
Omages & --- & 49K & Geometry, albedo (resampled) \\
Ours & 191 & 262K & Geometry, albedo, charts, cuts \\
\bottomrule
\end{tabular*}
\end{table}

\paragraph{Capacity.}
Hunyuan3D~2.1 uses as many latent scalars for geometry alone as we use for all outputs, and SparseFlex over five times as many (\Table{s-q-capacity}). The two autoencoders of TRELLIS.2 together have 8.7 times our parameters.

\section{UV atlases}
\label{sec:s-atlases}

\begin{figure*}[t]
\centering
\includegraphics[width=.91\textwidth]{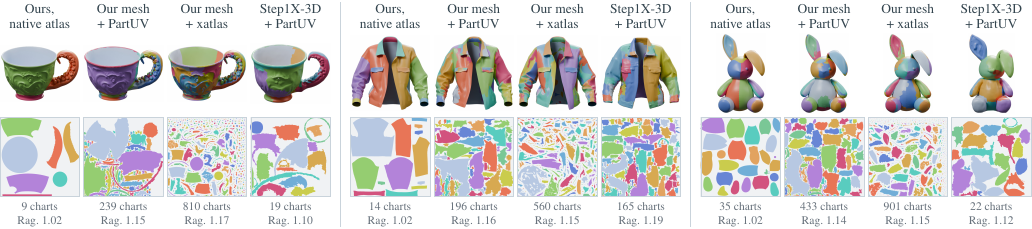}
\caption{\textbf{On our meshes, unwrappers cut far more charts than the native atlas, and on every mesh their chart outlines are more ragged.} Three assets generated from synthetic images. Each chart has one color, on the surface and in the UV square. For each asset, from left: our native atlas, PartUV and xatlas on our mesh decimated to about 40K faces, and PartUV on the Step1X-3D mesh of the same input. The Step1X-3D meshes consist of one to three connected components, ours of 6 to 19. Below each square: chart count and raggedness (Rag., as in \Table{s-atlas}). PartUV's charts are packed with its default packer for display only.}
\label{fig:s-layouts}
\end{figure*}

We compare the native atlas with two unwrappers applied to our generated meshes, with an unwrapper applied to the meshes of other generators, and with artist-authored atlases (\Table{s-atlas}, \Figure{s-layouts}). xatlas~\citep{YoungXatlas} is the widely used unwrapper behind the baseline atlases of \Table{generation-summary}. The galleries instead show released exports (\Figure{qual-generation}; \Sec{s-gallery}). PartUV~\citep{Wang2025PartUV} is a recent learning-based unwrapper: it splits a mesh along a learned part hierarchy~\citep{Liu2025PartField} and cuts each part into charts under a distortion threshold.

\paragraph{Statistics.}
All entries of \Table{s-atlas} are medians over assets, whereas \Table{generation-summary} reports means. For each atlas we report the following.

\noindent\textbf{Charts}: the number of charts, and the number of charts that hold at least 0.1\% of the surface.

\noindent\textbf{Conformal distortion (Conf.)}: $\sigma_1/\sigma_2\ge1$, the ratio of the singular values of a triangle's UV map, averaged over an asset with surface-area weights. It equals 1 where the map preserves angles.

\noindent\textbf{Compactness (Comp.)}: $P^2/(4\pi A)$ for the surface-weighted median chart, with $P$ its perimeter and $A$ its area in UV. It is 1 for a disc and grows as charts become less compact.

\noindent\textbf{Raggedness (Rag.)}: the total length of the chart outlines in UV divided by their length when walked in steps of 2\% of the square root of the asset's surface area, converted to each chart's UV scale. It is near 1 for smooth outlines and grows as they become more ragged.

\noindent\textbf{Effective chart count} of \Table{generation-summary}: $\exp(-\sum_k p_k\log p_k)$, with $p_k$ the share of the surface area in chart $k$. It equals $K$ for $K$ charts of equal area.

\begin{table}[!htb]
\centering
\caption{\textbf{Atlas statistics.} Medians over assets. Top: Sketchfab inputs of \Table{generation-summary} and available artist atlases. Middle: our single-component outputs. Bottom: synthetic-image inputs. Unwrappers use meshes decimated to about 40K faces; PartUV's default threshold is 1.25. ---: not evaluated. Metrics: \Sec{s-atlases}.}
\label{tab:s-atlas}
{\footnotesize\setlength{\tabcolsep}{2.5pt}\renewcommand{\arraystretch}{0.91}
\begin{tabular*}{\linewidth}{@{\extracolsep{\fill}}lrrrrr@{}}
\toprule
Mesh and UVs & Charts & ${\geq}0.1\%$ & Conf. & Comp. & Rag. \\
\midrule
\tabgroup{6}{Sketchfab} \\
Artist & 38 & --- & 1.24 & 1.77 & 1.025 \\
Ours, native & 37 & 24 & 1.60 & 1.69 & 1.029 \\
Ours + PartUV & 493 & 74 & 1.05 & 2.64 & 1.145 \\
Ours + PartUV, threshold 3 & 229 & 67 & 1.06 & 2.58 & 1.148 \\
Ours + xatlas & 968 & 79 & 1.03 & 2.93 & 1.114 \\
\addlinespace[1pt]
\tabgroup{6}{Sketchfab, single-component meshes} \\
Ours, native & 4.5 & 4.5 & 1.32 & 1.44 & 1.010 \\
Ours + PartUV & 56 & 25 & 1.01 & 2.52 & 1.119 \\
Ours + PartUV, threshold 3 & 48 & 21 & 1.02 & 2.28 & 1.120 \\
Ours + xatlas & 671 & 29 & 1.02 & 3.42 & 1.118 \\
\addlinespace[1pt]
\tabgroup{6}{Synthetic images} \\
Ours, native & 82 & 40 & 1.28 & 1.79 & 1.040 \\
Ours + PartUV & 620 & 102 & 1.06 & 2.72 & 1.132 \\
Ours + PartUV, threshold 3 & 362 & 96 & 1.07 & 2.59 & 1.129 \\
Step1X-3D + PartUV & 73 & 51 & 1.03 & 2.94 & 1.150 \\
Hunyuan3D 2.1 + PartUV & 150 & 70 & 1.04 & 2.90 & 1.167 \\
TripoSG + PartUV & 217 & 84 & 1.04 & 2.94 & 1.173 \\
TRELLIS.2 + PartUV & 3,391 & 160 & 1.06 & 2.39 & 1.173 \\
Pixal3D + PartUV & 3,389 & 172 & 1.07 & 2.45 & 1.183 \\
\bottomrule
\end{tabular*}
\par}
\end{table}

\paragraph{Unwrappers on our meshes.}
We run the public release of PartUV at its default threshold of 1.25, and xatlas as in \Table{generation-summary}, on our meshes decimated to about 40K faces. Both produce many more charts than the native atlas, with Sketchfab medians of 493 and 968 against 37, and on every asset the native atlas has fewer charts than either unwrapping. Its charts also have smoother outlines and are more compact, at the cost of higher conformal distortion.

The difference persists under two additional controls. Relaxing PartUV's distortion threshold to 3 lowers its median to 229 charts, still well above the native atlas. Even at a threshold of 50, the median remains about 200 charts. Restricting the comparison to meshes with one connected component gives medians of 4.5 native charts, 48 for PartUV at threshold 3, and 671 for xatlas. Thus, the chart-count gap is not explained by the default PartUV threshold or by our meshes having separate components. At full resolution, PartUV still produces a median of 522 charts.

\paragraph{Unwrapping other generators.}
The lower block of \Table{s-atlas} applies PartUV to the mesh of each generator. PartUV cuts the fewest charts on the Step1X-3D meshes, whose geometry is simpler and smoother than ours (\Figure{s-layouts}). There, too, its charts follow recognizable regions less closely than the native charts. On the TRELLIS.2 and Pixal3D meshes it cuts more than 3,000. For every generator, PartUV's charts are less compact and more ragged in the median than our native charts.

\begin{figure*}[!b]
\centering
\includegraphics[width=.82\textwidth]{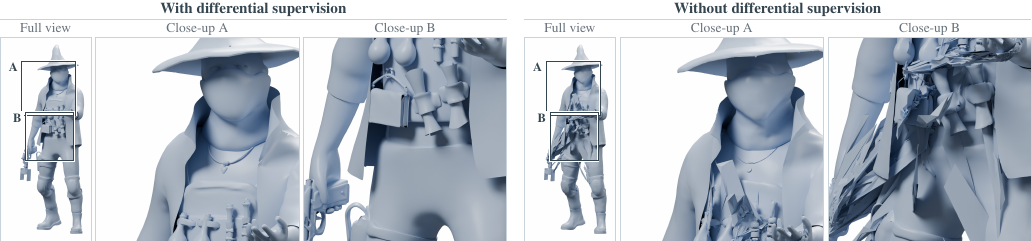}
\caption{\textbf{Without differential supervision, thin and creased geometry breaks up.} One held-out character reconstructed by the full model (left) and by the model trained without $\mathcal L_{\rm diff}$ (right). Close-up A: hat and mask. Close-up B: without $\mathcal L_{\rm diff}$, the straps and gear on the chest break into shards and spikes.}
\label{fig:s-q-diff}
\vspace{6pt}
\includegraphics[width=.82\textwidth]{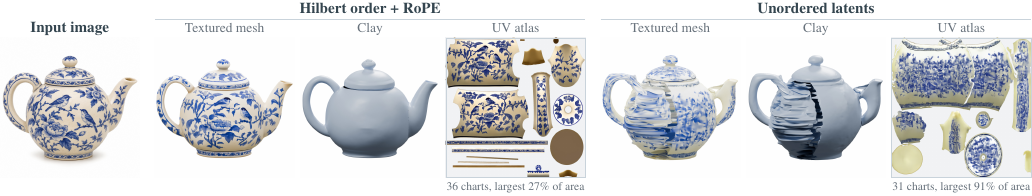}
\caption{\textbf{Without the latent order, the surface breaks into slabs and the atlas loses its layout.} The generators of \Table{ablations}c, trained with Hilbert ordering and RoPE (left) and without either (right): textured, in clay, and the UV atlas. With the order, charts are separate, have clean outlines, and carry the motif of the input. Without it, one ragged chart holds 91\% of the surface (27\% with the order) and the motif is distorted.}
\label{fig:s-q-order}
\end{figure*}

\paragraph{Artist atlases.}
In median chart count, compactness, and raggedness, our generated atlases are close to the artist atlases of the assets that the inputs were rendered from (\Table{s-atlas}, top).

\paragraph{Conformal distortion in \Table{generation-summary}.}
The mean conformal distortion in \Table{generation-summary} is sensitive to nearly degenerate UV triangles, for which $\sigma_1/\sigma_2$ grows without bound. Our mean is 2.97, and our median asset scores 1.60. For the artist atlases, the mean exceeds $10^4$, and the median asset scores 1.24. The 99th percentile of the triangle ratio is also lower for our atlases: 20.6 against 407.9 for the artist atlases prepared as for training. Against xatlas, our atlases accept more stretch in exchange for fewer seams, as in \Sec{gen-results}.

\section{Ablations}
\label{sec:s-q-ablations}

\paragraph{Differential supervision.}
In \Table{ablations}a, the full model has a CD of 0.83 ($\times10^3$) and an NC of 0.985, compared with 2.39 and 0.958 for the model trained without $\mathcal L_{\rm diff}$. In \Figure{s-q-diff}, the full model keeps thin and creased geometry continuous.

\paragraph{Latent order.}
Without Hilbert ordering and RoPE (\Table{ablations}c), the generated surface breaks into stacked slabs and loses its atlas layout, with a single ragged chart absorbing 91\% of the surface area (\Figure{s-q-order}).

\section{Editing generated assets}
\label{sec:s-more}

This section extends the editing results of \Sec{editing}. Connected components of generated assets are moved separately and chosen charts are repainted (\Sec{s-parts}), and a tiling pattern replaces whole atlas images (\Sec{s-retexturing}).

\subsection{Moving parts and editing charts}
\label{sec:s-parts}

Our generated assets consist of connected components, many of them recognizable pieces of the object, while in \Figure{qual-generation} all but one baseline mesh appears as one component. The pieces can therefore be moved whole, as the toaster and hats of \Figure{editing} were, with nothing cut, filled, or remeshed (\Figure{s-edits}b). A connected component may contain several UV charts. In this figure, vertices with identical stored positions count as one, so the vertices duplicated along UV cuts do not split a component.

\clearpage
\onecolumn
\begingroup\centering
\captionsetup{type=figure}
\includegraphics[width=.74\textwidth]{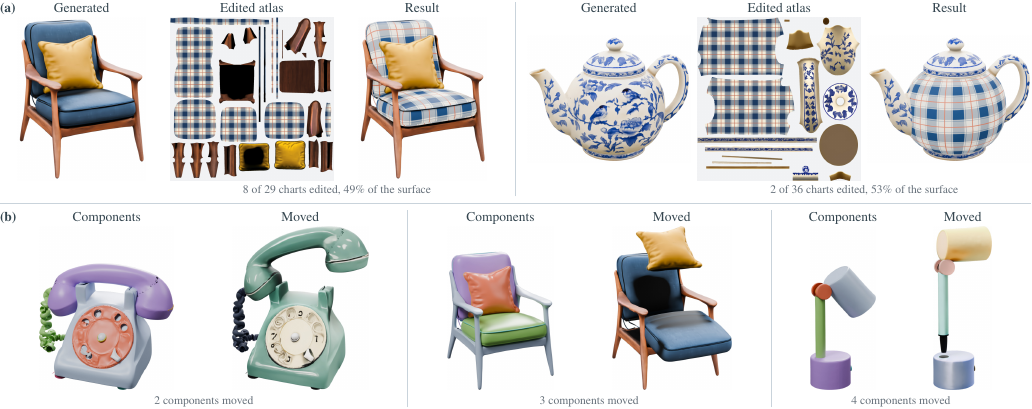}
\captionof{figure}{\textbf{Charts can be repainted in 2D and components moved whole.} (a)~One plaid image copied into chosen charts of the atlas image and rendered on the unchanged mesh: the eight charts of an armchair's two cushions, and the two charts of a teapot's body. Nothing is masked, projected, or unwrapped in 3D. (b)~Three assets colored by connected component (below 0.2\% of the surface: light gray), and textured after rigid moves of the components that form the handset, the pillow and seat cushion, and the shade and stem.}
\label{fig:s-edits}
\par\endgroup
\vspace{3pt}

\noindent\begin{minipage}[t]{0.45\textwidth}
Our exported meshes in the unwrapping study of \Sec{s-atlases} have a median of 16 connected components.

\vspace{-6pt}
\paragraph{Editing chosen charts.}
Because a chart is one connected region both on the surface and in the atlas image, repainting chosen charts in a 2D editor retextures exactly those regions (\Figure{s-edits}a). An edit can span several charts: the cushions and teapot body are repainted by selecting their charts together.

\vspace{2pt}
\subsection{Retexturing in 2D}
\label{sec:s-retexturing}

A 2D pattern placed in the atlas image is continuous within a chart (\Figure{s-retexturing}). It runs across our large charts, and on the baseline exports, changes in its direction reveal the chart boundaries. On the clothed figure our charts are whole panels, sleeves, and trouser legs.
\end{minipage}\hfill%
\begin{minipage}[t]{0.525\textwidth}
\vspace{0pt}
\centering
\captionsetup{type=figure}
\resizebox{.75\linewidth}{!}{\begingroup
\definecolor{RetextureInk}{HTML}{34454F}
\begin{tikzpicture}[x=1mm,y=1mm,every node/.style={inner sep=0pt,outer sep=0pt}]
\path[use as bounding box] (0,0) rectangle (85.3,56.2);
\node[anchor=south west] at (0,0.000) {\includegraphics[width=85.300mm]{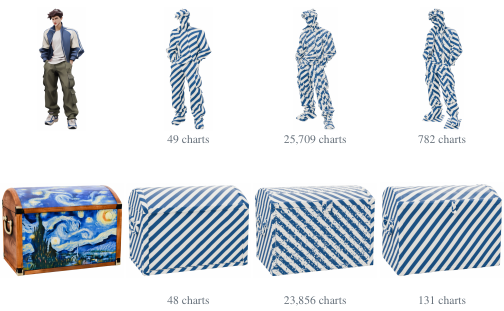}};
\node[anchor=base,text=RetextureInk,font=\fontsize{6.5}{7.5}\selectfont] at (10.4375,54.1) {Generated};
\node[anchor=base,text=RetextureInk,font=\fontsize{6.5}{7.5}\selectfont] at (31.9125,54.1) {Ours};
\node[anchor=base,text=RetextureInk,font=\fontsize{6.5}{7.5}\selectfont] at (53.3875,54.1) {TRELLIS.2};
\node[anchor=base,text=RetextureInk,font=\fontsize{6.5}{7.5}\selectfont] at (74.8625,54.1) {Hunyuan3D 2.1};
\end{tikzpicture}
\endgroup
}
\captionof{figure}{\textbf{The pattern breaks at chart boundaries.} The same pattern replaces each mesh's texture image at a matched average scale. Geometry and UVs are unchanged; baselines use their released exports. The character uses the conditioning image of \Figure{teaser}.}
\label{fig:s-retexturing}
\end{minipage}
\par\vspace{-4pt}

\section{Limitations}
\label{sec:s-q-failures}

{\looseness=-1
\Figure{s-q-failures} illustrates the limitations of \Sec{limitations}. Atlas cuts occasionally remain unwelded and produce local cracks. Separate components can still interpenetrate, and thin structures or small parts may be missing or detached. Fine texture detail can also be lost.\par}

More reliable boundary alignment and pairing could reduce the remaining cracks, while supervising contact between components could reduce interpenetration. Finer contour sampling could resolve narrow regions in the decoded support, while a larger latent budget could help retain more geometric and texture detail (\Sec{limitations}).

\vspace{3pt}
\noindent\begin{minipage}{\textwidth}
\centering
\captionsetup{type=figure}
\includegraphics[width=.72\textwidth]{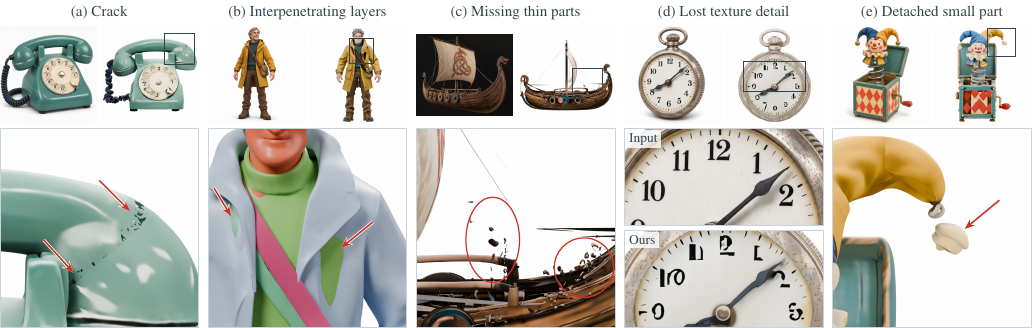}
\captionof{figure}{\textbf{Failure examples.} (a)~A local crack at an atlas cut of the telephone. (b)~The sweater passes through the coat while the two remain separate components (colored by connected component). (c)~Parts of the rigging are missing. (d)~The numerals of the dial are lost (input above, ours below). (e)~The bell is detached. Top: input image and generated asset with the close-up window. Bottom: detail views.}
\label{fig:s-q-failures}
\end{minipage}

\clearpage
\section{Additional generated assets}
\label{sec:s-gallery}

\begin{figure}[!htb]
\centering
\includegraphics[width=.91\textwidth]{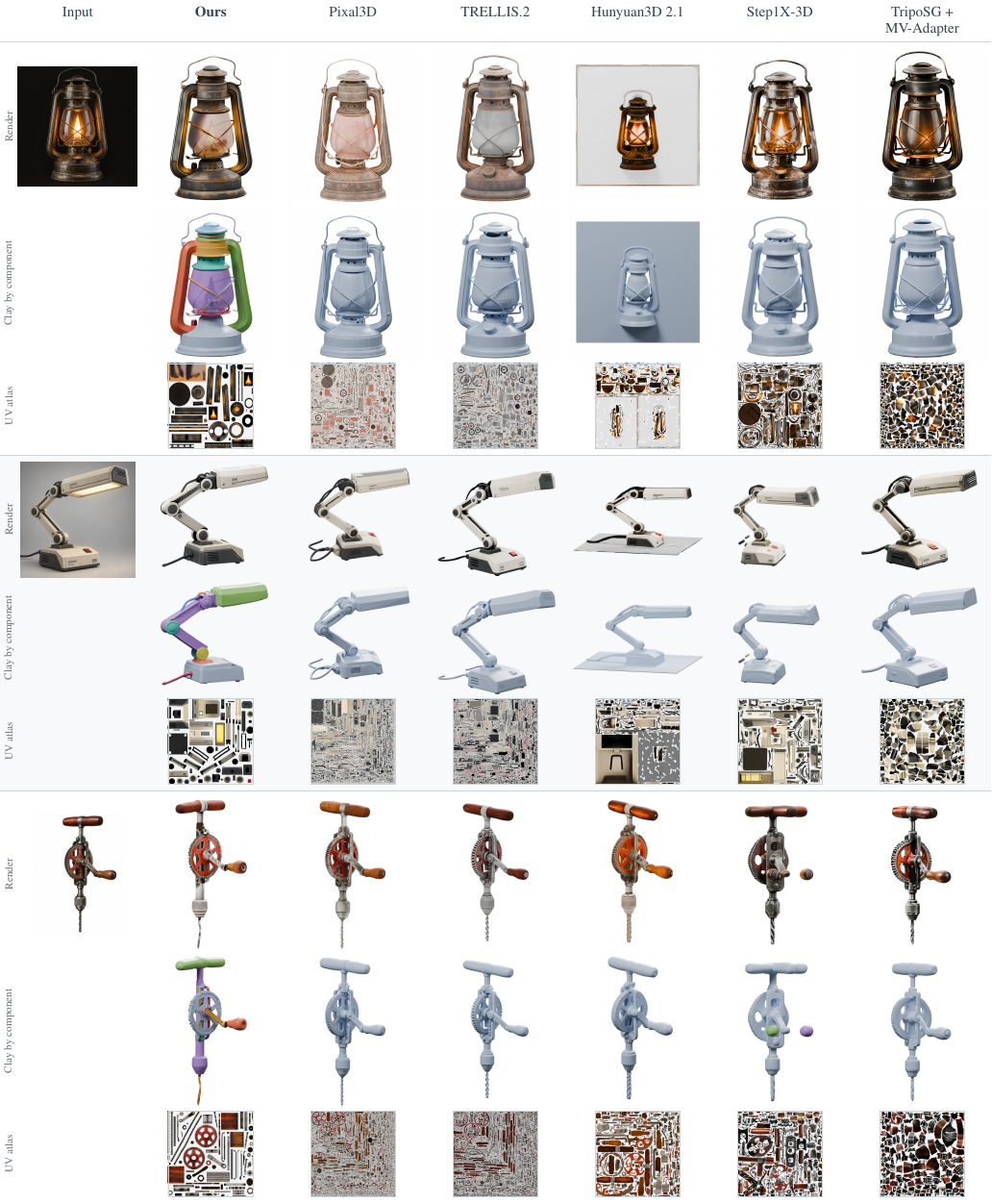}
\caption{\textbf{Generated assets for all six image-to-3D methods of \Table{generation-summary} (1 of 5).} Each block is one input image. Rows: the textured mesh, the same mesh in clay colored by connected component (components below 0.2\% of the surface in light gray), and the UV atlas, the base-color texture clipped to the mesh's own UV triangles. Our atlas is native, each baseline's is from its released export (as in \Figure{qual-generation}), and TripoSG is textured with MV-Adapter.}
\label{fig:s-gallery-1}
\end{figure}
\clearpage

\begin{figure}[p]
\centering
\includegraphics[width=.91\textwidth]{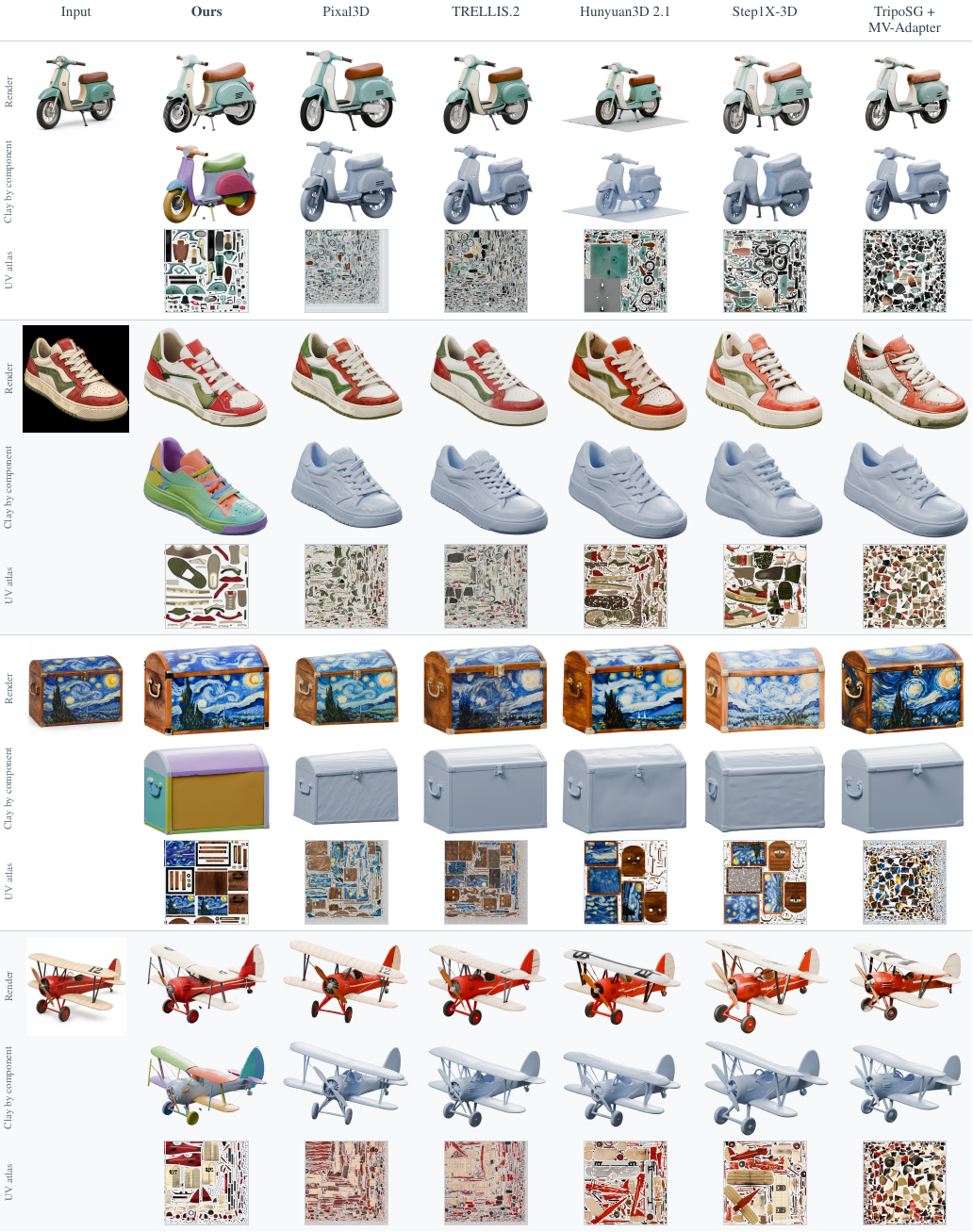}
\caption{\textbf{Generated assets for all six methods (2 of 5).} Layout as in \Figure{s-gallery-1}.}
\label{fig:s-gallery-2}
\end{figure}
\clearpage

\begin{figure}[p]
\centering
\includegraphics[width=.91\textwidth]{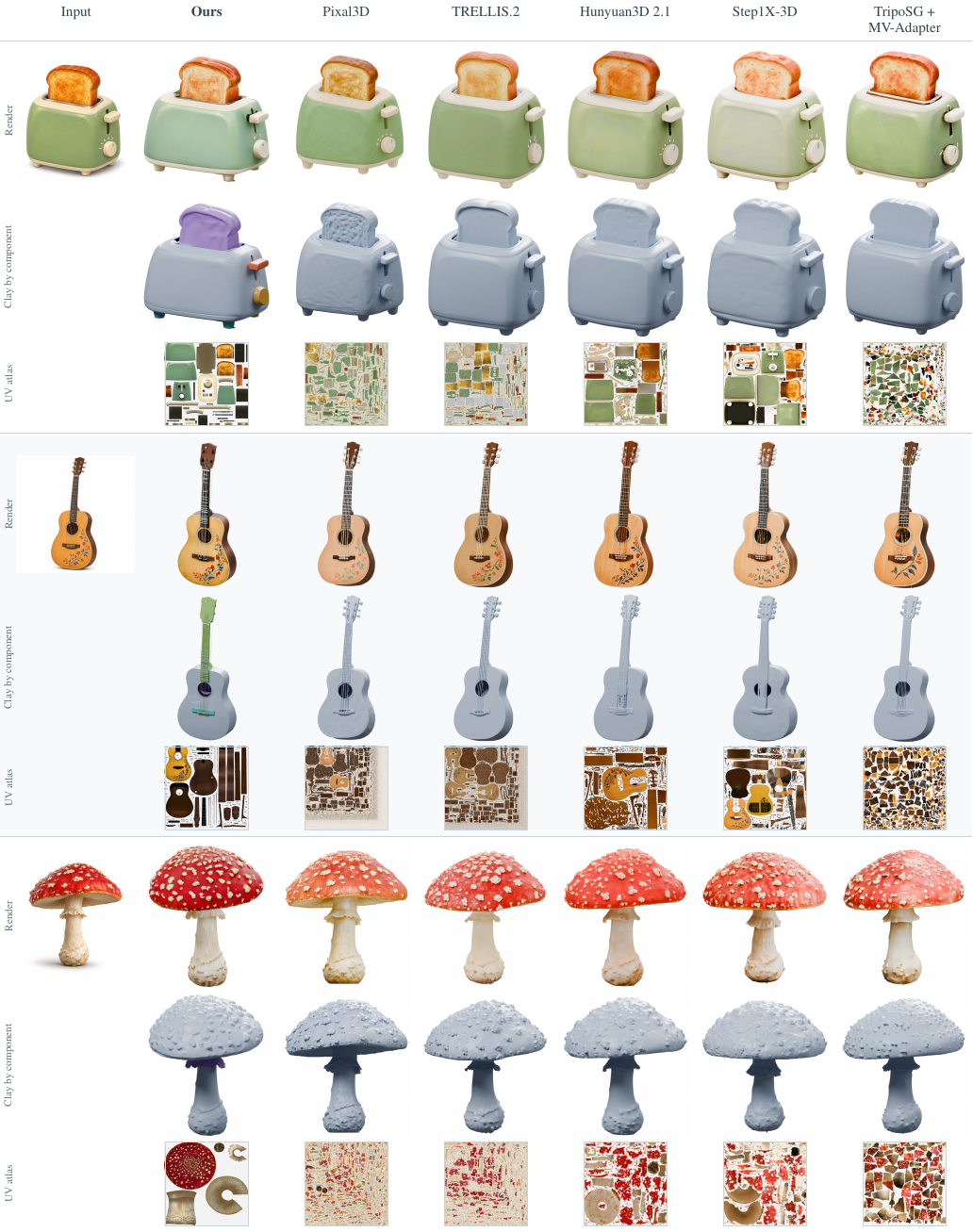}
\caption{\textbf{Generated assets for all six methods (3 of 5).} Layout as in \Figure{s-gallery-1}.}
\label{fig:s-gallery-3}
\end{figure}
\clearpage

\begin{figure}[p]
\centering
\includegraphics[width=.91\textwidth]{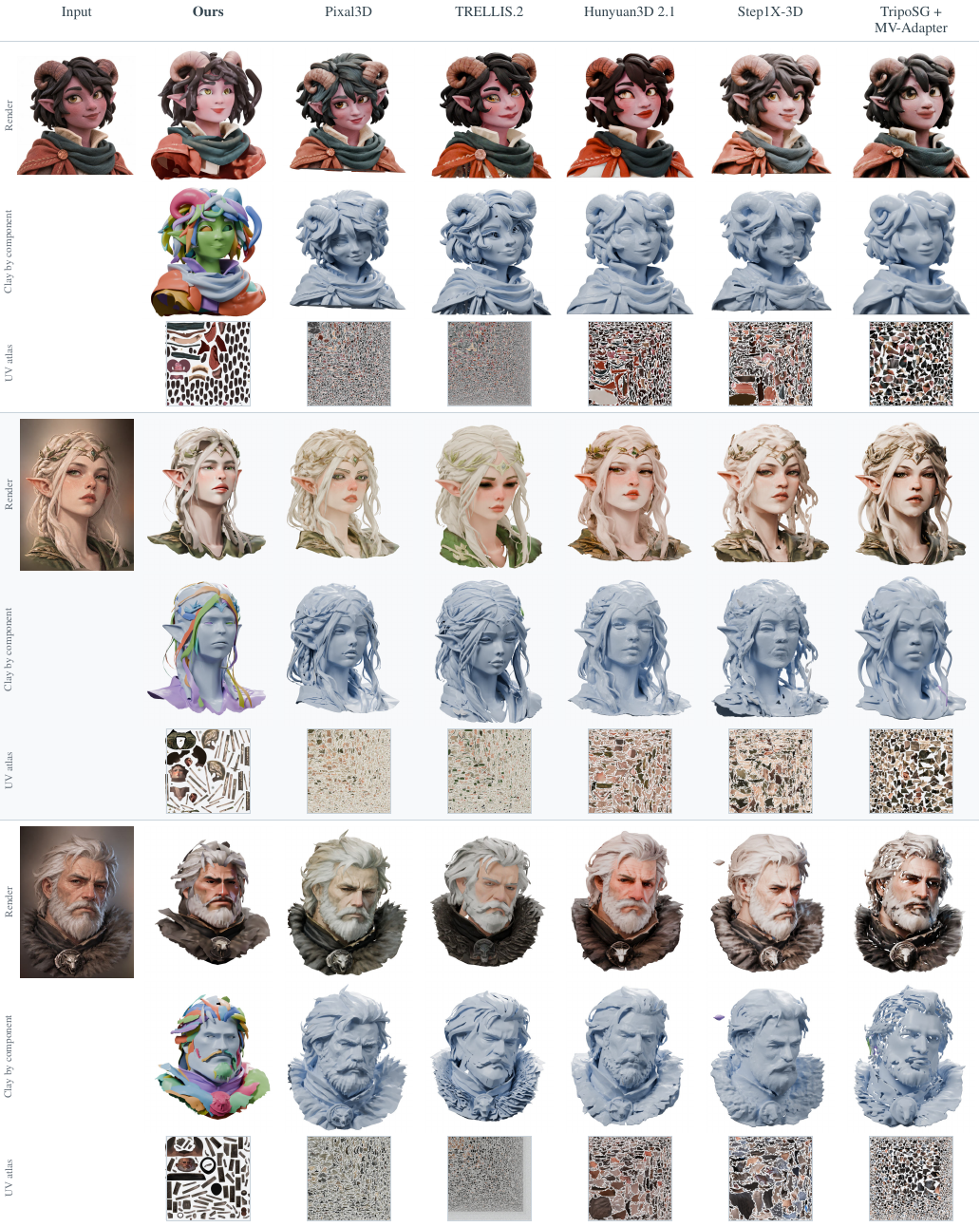}
\caption{\textbf{Generated assets for all six methods (4 of 5).} Layout as in \Figure{s-gallery-1}.}
\label{fig:s-gallery-4}
\end{figure}
\clearpage

\begin{figure}[p]
\centering
\includegraphics[width=.91\textwidth]{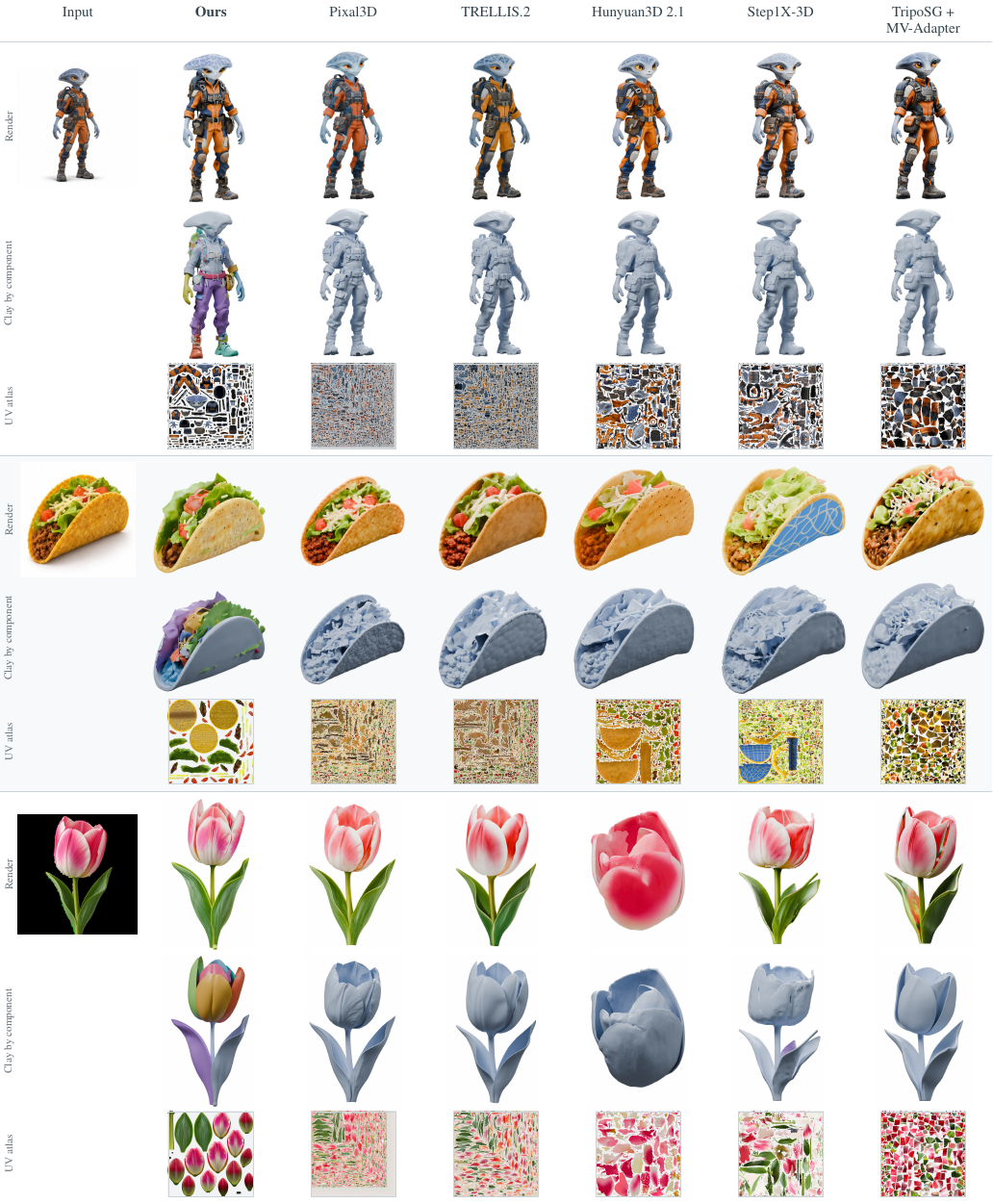}
\caption{\textbf{Generated assets for all six methods (5 of 5).} Layout as in \Figure{s-gallery-1}.}
\label{fig:s-gallery-5}
\end{figure}

\end{document}